\documentclass{article} % For LaTeX2e
\usepackage{iclr2027_conference,times}

\usepackage{amsmath,amsfonts,bm}

\def\eqref#1{equation~\ref{#1}}
\def\1{\bm{1}}

\DeclareMathAlphabet{\mathsfit}{\encodingdefault}{\sfdefault}{m}{sl}
\SetMathAlphabet{\mathsfit}{bold}{\encodingdefault}{\sfdefault}{bx}{n}

\usepackage{hyperref}
\usepackage{url}
\usepackage{booktabs}
\usepackage{graphicx}
\usepackage{colortbl}
\usepackage{multirow}
\usepackage{tikz}
\usepackage{tcolorbox}
\usepackage{float}
\usepackage{pgfplots}
\pgfplotsset{compat=1.18}
\usepackage{xcolor}
\usepackage{multirow}
\tcbuselibrary{breakable,skins}

\title{Dr.EMO: De-biased Reward Optimization for Emotionally Expressive Text-to-Speech}

\author{Haishu Zhao$^{1}$\thanks{Equal contribution.}~~, Yuan Ge$^{1*}$, Bingsen Zhou$^1$, Bingyu Liu$^1$, AoKai Hao$^1$, Kaiyang Ye$^{1}$\\   
\textbf{Junxiang Zhang$^1$, Chenglong Wang$^{1}$, Jingbo Zhu$^{1}$, Zhengtao Yu$^2$, Tong Xiao$^{1}$}\thanks{Corresponding author.} \\[0.5em]
$^1$ Northeastern University \\
$^2$ Kunming University of Science and Technology \\
}

\iclrfinalcopy
\begin{document}

\newcommand{\mymethod}{\textbf{METHOD}}

\maketitle

\begin{abstract}
Achieving natural and controllable emotional expression remains a key challenge in text-to-speech (TTS) synthesis. Reinforcement learning offers a promising approach through emotion reward optimization. However, such optimization relies on reward models that can reliably recognize emotions in synthesized speech. Since human-verified emotional labels for synthesized speech are scarce, existing methods typically employ speech emotion recognition (SER) models trained on real human speech as reward models. Yet, we identify a substantial misalignment between such models and human judgments on synthesized speech. To address this issue, we curate an open-source dataset of manually filtered synthesized speech with clear emotional expression and train a de-biased emotion reward model that better aligns with human judgments. Based on this model, we introduce \textsc{Dr.EMO}, a post-training framework that integrates human-aligned emotion reward modeling with multi-objective group relative policy optimization to enhance emotional expressiveness while preserving general TTS capabilities. Experiments demonstrate that \textsc{Dr.EMO} achieves state-of-the-art emotional expressiveness among the evaluated systems, with over $90\%$ of synthesized utterances exhibiting clear emotional expression. Our findings highlight the importance of reliable, de-biased rewards for effective emotional TTS training.\footnote{\url{https://github.com/965002973/De-biased-Reward-Optimization}}
\end{abstract}

\section{Introduction}
Driven by the rapid evolution of generative neural networks, text-to-speech (TTS) synthesis has achieved remarkable milestones \citep{ren2019fastspeech, li2023styletts, chen2025f5, wang2025maskgct, lee2025ditto}. In particular, neural codec token language modeling has emerged as a leading approach for speech generation with the emergence of Large Language Models \citep{du2024cosyvoice, chen2024vall, anastassiou2024seed, chen2025neural, nishimura2025hall}.
Despite the rich semantic and paralinguistic features inherent in codec tokens, it remains challenging to accurately predict tokens that harmonize correct content with nuanced emotional expression. This limits the ability of current TTS models to synthesize expressive speech that mirrors human interaction.

Recent studies have explored post-training methods to improve emotional expressiveness in TTS models \citep{yang2025emovoice, zhou2026indextts2, gao2025emo, chen2026flexivoice}. Off-policy controllable TTS approaches, represented by supervised fine-tuning (SFT), are known for training stability and data efficiency \citep{yang2025emovoice, zhou2026indextts2, gao2025emo}. However, off-policy post-training often suffers from catastrophic forgetting and limited generalization \citep{agarwal2024policy, lu2025onpolicydistillation}. 
% In contrast, on-policy methods, including reinforcement learning (RL) and on-policy distillation (OPD), sample from the model's own predictive distribution, enabling exploration of regions in the distribution tail that are typically neglected by SFT \citep{gao2025differentiable, chen2026flexivoice}.
In contrast, on-policy methods based on reinforcement learning (RL) sample from the model's own predictive distribution, enabling exploration of regions in the distribution tail that are typically neglected by SFT \citep{gao2025differentiable, chen2026flexivoice}.

However, a critical limitation of existing RL methods is that they overlook the gap between human and synthesized speech \citep{ge2026emotion, wang2025rrpo}. RL relies on reward signals to determine the optimization direction of the policy model. While current emotion controllable RL methods typically use the predictions of Speech Emotion Recognition (SER) models as reward signals, \citet{ge2026emotion} show that SER models trained on real human speech distributions fail to generalize effectively to synthesized speech distributions. Consequently, using SER models as reward signals or evaluation metrics yields biased estimates of human emotional preferences \citep{an2024funaudiollm, wang2025spark, ji2025controlspeech, chen2025emova, zhang2025vevo, zhao2026stylebench}.

\begin{figure}[t]
    \centering
    \includegraphics[width=\linewidth]{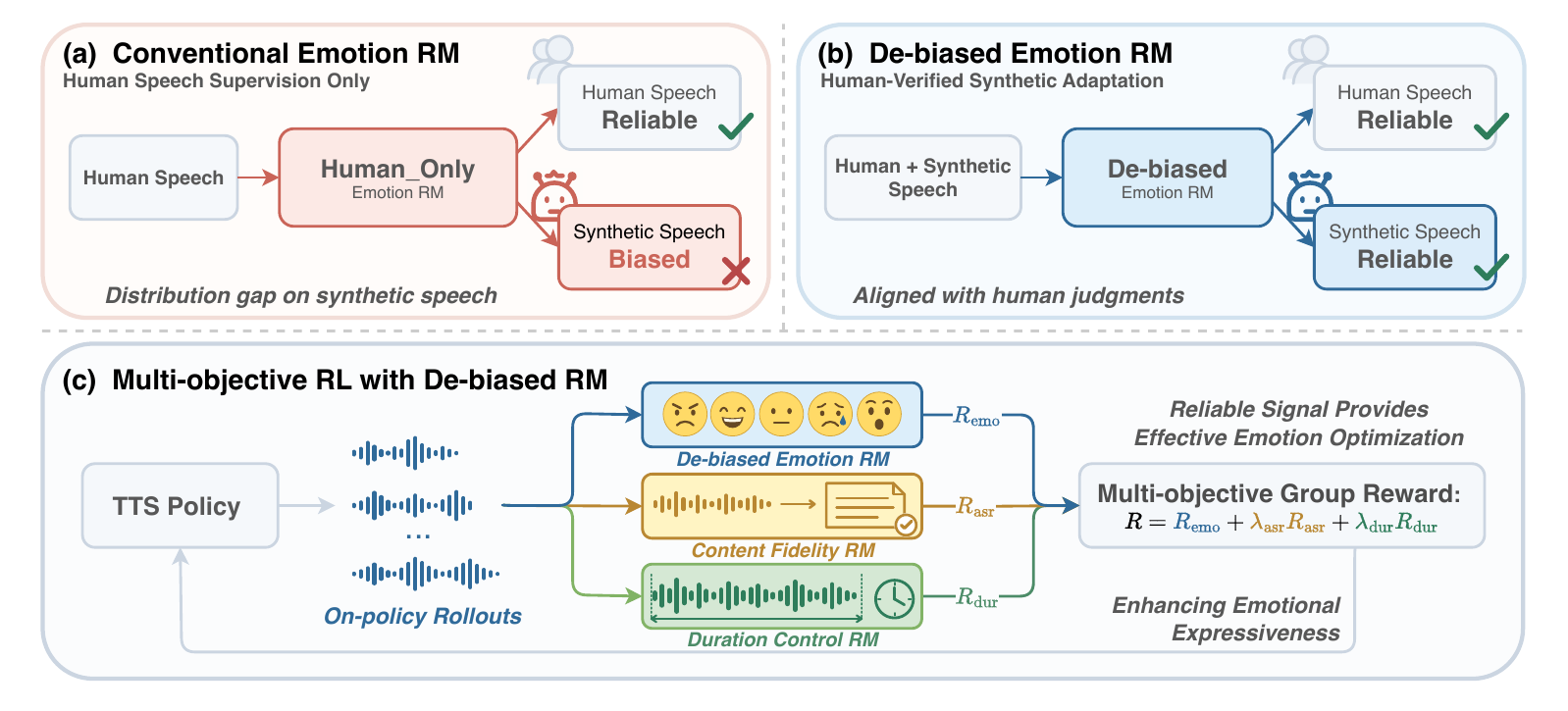}
    \caption{Overview of \textsc{Dr.EMO}: reward model de-biasing and multi-objective GRPO for emotional TTS. (a) Emotion reward models trained on human speech produce biased predictions on synthesized speech because of the distribution gap. (b) Training on mixed human and synthesized speech yields a de-biased reward model. (c) Multi-objective GRPO combines emotion, ASR, and duration rewards to improve emotional expressiveness while preserving general TTS capabilities.}
    \label{fig:framework}
\end{figure}

After identifying the bias in SER reward models, we propose \textsc{Dr.EMO}, a post-training framework specifically designed to enhance the perceptual salience of emotional expression in synthesized speech, as illustrated in Figure~\ref{fig:framework}. Specifically, we first curate an open-source synthesized dataset with explicit emotional expression to develop Qwen2.5-Omni-SER, a de-biased reward model whose agreement with human judgments exceeds that of off-the-shelf SER models by over $25$ percentage points. Through systematic comparisons of reward models and their downstream optimization performance, we provide empirical insights into effective emotion reward modeling for emotional TTS. We then integrate the de-biased reward model into multi-objective GRPO to enhance emotional expressiveness while largely preserving general TTS capabilities. Human evaluation further confirms the effectiveness of \textsc{Dr.EMO}, with $91.1\%$ and $91.7\%$ of utterances successfully expressing the target emotion on two backbones, respectively, achieving state-of-the-art performance among the evaluated systems and improving upon their original counterparts by at least $29$ percentage points.
In all, our contributions are:

\begin{itemize}

    \item We identify the misalignment between SER predictions and human judgments of emotional expression in synthesized speech. The biased reward signals provide unreliable guidance for emotional TTS training, limiting emotional expressiveness.

    \item We curate an open-source dataset of 8K manually filtered synthesized utterances with clear emotional expression, supporting reliable reward model adaptation to synthesized speech.

    \item We develop Qwen2.5-Omni-SER, a de-biased emotion reward model trained on real and curated synthesized speech, which better aligns with human judgments, provides more reliable reward guidance, and generalizes to unseen TTS systems.

    \item We introduce Dr.EMO, a post-training framework that integrates de-biased emotion reward modeling with multi-objective GRPO. Experiments across two TTS backbones demonstrate state-of-the-art emotional expressiveness among the evaluated systems while largely preserving general TTS capabilities.
\end{itemize}

\section{Related Work}

\subsection{Emotion Controllable Speech Synthesis}
The goal of text-to-speech is to synthesize intelligible and natural speech, with emotion playing a crucial role \citep{tan2021survey, xie2025towards}. Emotion controllable TTS models can broadly be categorized into: 
(i) \textit{Zero-shot Synthesis} facilitates controllable synthesis by leveraging the paralinguistic attributes of reference audio, such as emotion and timbre, akin to the mechanisms of voice conversion \citep{mohammadi2017overview, sisman2020overview}.
(ii) \textit{Description-based Synthesis} utilizes additional category labels or natural language for emotion control. Natural language allows users to exercise more nuanced and fine-grained emotion control over the synthesized speech.
The advanced TTS system combines two emotion control methods \citep{zhu2026omnivoice}, yet it still faces the problem of insufficiently expressive emotional delivery. 
Therefore, recent studies also explore post-training methods to improve emotional expressiveness in TTS models.

\subsection{RL in Text-to-Speech Synthesis}
Reinforcement learning is a promising preference alignment method in the field of LLMs \citep{ouyang2022training, rafailov2023direct, shao2024deepseekmath} and has garnered significant attention in text-to-speech tasks in recent years. 
Current works explore leveraging Direct Preference Optimization (DPO) \citep{rafailov2023direct} to improve overall speech quality in TTS systems, including intelligibility, naturalness, and speaker consistency \citep{anastassiou2024seed, hussain2025koel, tian2025preference, zhang2025advancing}. Emo-DPO further extends DPO to enhance fine-grained emotional controllability in speech synthesis \citep{gao2025emo}. UNO \citep{chen2024enhancing} and RIO \citep{hu2024robust} improve the DPO algorithm by incorporating subjective uncertainty in reward signals and introducing self-supervised preference signals that eliminate the need for manual annotations, respectively. 
In addition, CosyVoice3 \citep{du2025cosyvoice} and DiffRO \citep{gao2025differentiable} directly compute differentiable rewards on speech tokens instead of relying on synthesized audio, improving efficiency and stability in large-scale text-to-speech model post-training. 

Compared to DPO, Group Relative Policy Optimization (GRPO) \citep{shao2024deepseekmath} enables on-policy, group-relative optimization without requiring a separate learned value model, while also improving sample efficiency during policy training. Building on this, \citet{gao2025explore} explore differentiable reward-based GRPO to further enhance TTS performance, while FlexiVoice \citep{chen2026flexivoice} extends GRPO to a multi-objective framework for more advanced instruction-following capabilities across diverse and competing generation objectives.

However, recent works using SER models trained on human speech as the reward model often overlook the gap in emotion understanding between human and synthesized speech \citep{ge2026emotion}, resulting in biased estimates of true human emotional preferences. Moreover, existing reward optimization methods \citep{wang2025rrpo} do not explicitly address emotion reward bias arising from the distribution gap between human and synthesized speech.

\begin{table}[t]
    \centering
    \caption{
    Emotion consistency (\%) between SER predictions and human judgments on synthesized speech. We compare Emotion2vec~\citep{ma2024emotion2vec} and Qwen2.5-Omni~\citep{xu2025qwen25omnitechnicalreport} before (I) and after (II) reward de-biasing. For each target emotion, Positive denotes utterances judged to express the target emotion, where consistency requires predicting that emotion; Negative denotes unsuccessful utterances, where consistency requires not predicting the target emotion.
    }
    \vspace{0.1in}
    \label{Consistency}
    \begin{tabular}{@{}lcccccc@{}}
        \toprule
        & \textbf{Category} & \textbf{Angry} & \textbf{Happy} & \textbf{Neutral} & \textbf{Sad} & \textbf{Surprised}\\  \midrule

        \multicolumn{7}{l}{\cellcolor{black!10}
        \textbf{\textit{I. Vanilla Speech Emotion Recognition Models}}} \\
        \multirow{2}{*}{~Emotion2vec} & Positive & 72.4 & 57.0 & 74.2 & 29.2 & 18.3 \\
                & Negative & 100.0 & 68.1 & 0.0 & 90.6 & 95.9 \\ \midrule

        \multirow{2}{*}{~Qwen2.5-Omni} & Positive & 9.7 & 11.7 & 80.3 & 1.2 & 1.6\\
                & Negative & 100.0 & 80.6 & 0.0 & 96.9 & 100.0 \\ \midrule

        \multicolumn{7}{l}{\cellcolor{black!10}
        \textbf{\textit{II. Fine-tuning SER Models with Synthesized Speech}}} \\
        \multirow{2}{*}{~Emotion2vec-SFT} & Positive & 82.7 & 34.4 & 84.3 & 31.0 & 48.4 \\
                & Negative & 50.0 & 83.3 & 0.0 & 90.6 & 83.8 \\ \midrule
        \multirow{2}{*}{~Qwen2.5-Omni-SER} & Positive & 100.0 & 78.1 & 96.0 & 82.7 & 92.1 \\
                & Negative & 25.0 & 50.0 & 50.0 & 53.1 & 60.8 \\ 

        \bottomrule
    \end{tabular}
\end{table}

\section{Emotion Reward Models Adapted to Synthesized Speech}
\subsection{Misalignment Between SER Predictions and Human Judgments}
\label{sec:3.1}
Existing RL-based TTS methods often use speech emotion recognition (SER) models trained on real human speech as reward models, implicitly assuming that they generalize to synthesized speech. However, the distribution gap between real and synthesized speech may undermine their reliability~\citep{ge2026emotion}. We therefore examine whether commonly used SER models agree with human judgments of emotional expression on synthesized speech.
 
We select 200 distinct texts and synthesize each with CosyVoice2~\citep{du2024cosyvoice} under five target emotions: \textit{angry}, \textit{happy}, \textit{neutral}, \textit{sad}, and \textit{surprised}, yielding a held-out set of 1K utterances. For reward model evaluation, human annotators adopt a moderately relaxed criterion that accepts weak but recognizable target-emotion cues, which may provide informative reward signals during early-stage policy optimization  in subsequent GRPO training. We evaluate Emotion2vec~\citep{ma2024emotion2vec}, a widely used SER model for TTS evaluation and RL alignment, and Qwen2.5-Omni-3B~\citep{xu2025qwen25omnitechnicalreport}, an open-source multimodal model with strong speech understanding. For each emotion, samples are divided into positive and negative subsets according to human judgments, resulting in $816$ positive and $184$ negative utterances. This class imbalance naturally arises from the TTS output distribution rather than deliberate data selection. We retain this distribution to evaluate the alignment of emotion rewards with human judgments on actual TTS outputs rather than on an artificially balanced benchmark. Additional class-sensitive analyses are provided in Appendix~\ref{app:reward_alignment}.

As demonstrated in \hyperref[Consistency]{Table~\ref*{Consistency} (I)}, neither off-the-shelf model aligns reliably with human judgments. Emotion2vec achieves only $58.7\%$ overall agreement, despite its widespread use in emotional TTS evaluation and RL training, while Qwen2.5-Omni reaches just $36.4\%$. These results suggest that SER models trained primarily on human speech do not reliably generalize to synthesized speech, and that general speech understanding does not necessarily translate into robust emotion recognition. Accordingly, using such models directly as rewards may provide unreliable supervision for RL-based emotional TTS training, highlighting the need for reward models that better align with human perception of emotional expression in synthesized speech.

\subsection{Reward De-biasing for Synthesized Speech}
\label{sec:3.2}
We therefore adapt both SER backbones to synthesized emotional speech for more reliable reward modeling. In this work, we use \emph{bias} to refer to the systematic misalignment between SER predictions and human judgments on synthesized speech, and define \emph{de-biasing} as adapting the reward model to better reflect human-perceived emotional expression in generated TTS outputs.

To obtain reliable and human-grounded supervision, we construct a human-verified training set containing 8K synthesized utterances with clear emotional expression and 4K real human speech utterances. Since existing SER models are themselves unreliable on synthesized speech, directly using their predictions as labels could propagate the same misalignment into subsequent reward model training. We therefore manually screen the synthesized data to ensure that each retained utterance clearly expresses its target emotion. Both subsets are balanced across the five emotion categories and do not overlap with the 1K held-out evaluation set described in Section~\ref{sec:3.1}.

We then update the speech encoders together with their SER prediction heads during adaptation. Specifically, we unfreeze the embedding parameters of Emotion2vec~\citep{ma2024emotion2vec} and the Whisper encoder of Qwen2.5-Omni~\citep{xu2025qwen25omnitechnicalreport}, along with their corresponding prediction heads. Jointly optimizing the encoders and prediction heads helps the models capture emotion-relevant prosodic patterns in synthesized speech and better align their predictions with human judgments.

We evaluate both adapted models on the same 1K held-out set constructed in Section~\ref{sec:3.1} for a direct comparison. As shown in \hyperref[Consistency]{Table~\ref*{Consistency} (II)}, Emotion2vec-SFT achieves $63.9\%$ overall agreement, improving by $5.2$ percentage points over its off-the-shelf counterpart. This limited improvement is consistent with the limitations of Emotion2vec reported by \citet{ge2026emotion}, suggesting that the effectiveness of reward de-biasing depends on the underlying SER backbone. In comparison, Qwen2.5-Omni-SER achieves $84.1\%$ agreement, corresponding to improvements of $47.7$ percentage points over the original Qwen2.5-Omni and $25.4$ percentage points over off-the-shelf Emotion2vec. Further analyses of reward model reliability are provided in Appendix~\ref{app:reward_alignment}. We therefore adopt Qwen2.5-Omni-SER as the final emotion reward model in \textsc{Dr.EMO}. 

\section{Learning Emotional Expression Through De-biased Rewards}
\label{sec:4}
\subsection{Multi-objective Reward Optimization}
\paragraph{GRPO.} Building on the de-biased emotion reward model introduced in Section~\ref{sec:3.2}, \textsc{Dr.EMO} optimizes emotional TTS with multi-objective Group Relative Policy Optimization (GRPO)~\citep{shao2024deepseekmath}. Given an input text $D_T$ and emotion control signal $C$, the TTS policy $S_\theta$ samples a group of $K$ candidates, $D_S^{(k)} \sim S_\theta(\cdot \mid D_T, C)$, where $k=1,\ldots,K$. Each candidate is assigned a multi-objective reward $r^{(k)}$, from which GRPO computes the group-relative advantage:
\begin{equation}
A^{(k)}
=
\frac{r^{(k)}-\mathrm{mean}(\{r^{(j)}\}_{j=1}^{K})}
{\mathrm{std}(\{r^{(j)}\}_{j=1}^{K})}.
\end{equation}

The policy is then optimized using the standard GRPO objective with clipping and KL regularization against the reference policy. As we adopt GRPO without modifying its optimization procedure, we focus below on the reward design for emotional TTS.

\paragraph{Rewards.} 
In the GRPO stage, we instantiate an emotion reward for emotional expressiveness and an ASR reward for content fidelity, which are described as follows.
\paragraph{(1) De-biased Emotion Reward.}
The emotion reward encourages the generated speech to express the target emotion $C$. We use Qwen2.5-Omni-SER from Section~\ref{sec:3.2} as the reward model $R_\phi$, which predicts
$\hat{C}=\arg\max_c R_\phi(c\mid D_S)$.
We then assign a discrete reward based on whether the target emotion is correctly recognized:
\begin{equation}
R_{\mathrm{emo}}(D_S,C)
=
\begin{cases}
+3, & \hat{C}=C,\\
-1, & \mathrm{otherwise}.
\end{cases}
\end{equation}
This discrete formulation reduces sensitivity to confidence calibration, while the asymmetric scale emphasizes successful target-emotion realization.

\paragraph{(2) ASR Reward.}
Optimizing emotional expression alone may encourage exaggerated acoustic patterns that improve emotion recognition while degrading linguistic fidelity. We therefore introduce an ASR-based reward to ensure that emotional optimization preserves the input content. Specifically, we use SenseVoiceSmall~\footnote{\url{https://huggingface.co/FunAudioLLM/SenseVoiceSmall}} as the ASR model $A$ to transcribe the generated speech as $\hat{D}_T=A(D_S)$, and define
\begin{equation}
R_{\mathrm{asr}}(D_T,\hat{D}_T)
=
\max\left(0,1-\mathrm{WER}(D_T,\hat{D}_T)\right).
\end{equation}
This reward provides graded supervision for content fidelity, decreasing as transcription errors increase. In addition, when $R_{\mathrm{asr}}<0.5$, indicating severe content corruption, we override the emotion reward and replace $R_{\mathrm{emo}}$ with $-2$ to prevent emotionally expressive but linguistically incorrect generations from receiving a positive optimization signal.

\subsection{Duration Reward in Emotional TTS Optimization}
\label{sec:duration_reward}
Although the ASR reward encourages content fidelity, it also introduces an undesirable optimization shortcut. The policy tends to reduce the speaking rate, making the resulting synthesized speech easier for the ASR model to transcribe. However, this produces overlong utterances and trailing speech~\citep{gao2025explore}. We therefore introduce a group-relative duration reward that penalizes unusually long or short candidates within each sampled group.

For the $K$ speech candidates sampled for the same input $(D_T,C)$, let $l_S^{(k)}$ denote the duration of the $k$-th utterance and let
\begin{equation}
    \widetilde{l}_S = \operatorname{median}\left(\left\{l_S^{(j)}\right\}_{j=1}^{K}\right)
\end{equation}
denote the median duration of the sampled group. Following \citet{gao2025explore}, we define the duration reward as
\begin{equation}
    R_{\mathrm{dur}}\!\left(D_S^{(k)}\right)
    = -\left|\frac{l_S^{(k)}-\widetilde{l}_S}{\widetilde{l}_S}\right|.
    \label{eq:duration_reward}
\end{equation}
This relative formulation is scale-normalized by the group-median duration and penalizes candidates whose durations deviate substantially from the typical duration within the sampled group. In particular, it suppresses abnormally long generations associated with slow speech and trailing artifacts without imposing a fixed duration across utterances of different lengths. Finally, we combine the three reward signals as $R = R_{\mathrm{emo}} + \lambda_{\mathrm{asr}}R_{\mathrm{asr}} + \lambda_{\mathrm{dur}}R_{\mathrm{dur}}$.
We set the coefficient of \(R_{\mathrm{emo}}\) to 1 and tune the remaining coefficients relative to its reward scale. We set \(\lambda_{\mathrm{asr}}=1\) and determine \(\lambda_{\mathrm{dur}}\) through the ablation study in Appendix~\ref{app:duration_ablation}. This configuration is used in all subsequent experiments.

\section{Experiments}

\subsection{Experimental Setup}
\label{sec:5.1}

\paragraph{Models and Baselines.}
We apply \textsc{Dr.EMO} to the official CosyVoice2-0.5B and CosyVoice3-0.5B backbones ~\citep{du2024cosyvoice,du2025cosyvoice}, using their original checkpoints as direct baselines. To isolate the effect of the emotion reward model, we compare \textsc{Dr.EMO} with GRPO variants that replace Qwen2.5-Omni-SER with Emotion2vec~\citep{ma2024emotion2vec} or Qwen2.5-Omni~\citep{xu2025qwen25omnitechnicalreport}. We further evaluate IndexTTS2, GPT-4o-TTS, and Gemini-2.5-Pro as external baselines. IndexTTS2 uses the same emotional prompt audio as the CosyVoice backbones for emotion conditioning. The prompts for emotion reward models and TTS systems are provided in Appendix~\ref{app:prompts}.

\paragraph{Datasets.}
For reward model SFT, we combine 8K synthesized utterances with 4K real-speech utterances.
The synthesized subset is generated using the textual content from LibriTTS-test\footnote{\url{https://openslr.trmal.net/resources/60/test-clean.tar.gz}} and SeedTTS-test~\citep{anastassiou2024seed}.
Specifically, we use CosyVoice2~\citep{du2024cosyvoice} to synthesize emotional speech conditioned on prompt audio sampled from RAVDESS~\citep{livingstone2018ravdess}, then manually filter and retain 8K utterances with explicit emotional characteristics.
For the real-speech subset, we randomly sample 4K utterances from TESS\footnote{\url{https://huggingface.co/datasets/myleslinder/tess}} and CREMA-D\footnote{\url{https://huggingface.co/datasets/AbstractTTS/CREMA-D}}. Each subset is balanced across five emotions: \textit{angry}, \textit{happy}, \textit{neutral}, \textit{sad}, and \textit{surprised}.

For GRPO training, we randomly sample 15K training and 3K validation texts from LibriTTS-train\footnote{\url{https://openslr.trmal.net/resources/60/train-clean-100.tar.gz}}. During rollout generation, we pair the training texts with emotional audio prompts sampled from RAVDESS. We follow the same prompt construction procedure used for reward model training. The training set contains 3K instances per emotion.
For held-out evaluation, we reuse the 200 held-out texts introduced in Section~\ref{sec:3.1} and synthesize each text under all five target emotions, yielding 1K utterances. These texts are sampled from LibriTTS-train without overlap with the training set.

\paragraph{Metrics.}
We evaluate WER computed by Whisper-Large-V3~\citep{radford2022robustspeechrecognitionlargescale}, speaker similarity using the cosine similarity of WavLM-large~\citep{DBLP:journals/jstsp/ChenWCWLCLKYXWZ22} speaker embeddings, and speech quality measured by DNSMOS~\citep{DBLP:conf/icassp/ReddyGC21} and UTMOSv2~\citep{DBLP:conf/slt/BabaNSS24}.
For automatic emotion evaluation, we report E-SIM, the cosine similarity between Emotion2vec~\citep{ma2024emotion2vec} embeddings of generated speech and prompt audio~\citep{zhang2025vevo}, and E2V-Acc, the percentage of TTS utterances whose Emotion2vec predictions match the target emotion~\citep{lin2026emolipolistwisepreferenceoptimization}. Given the limitations of automatic SER identified in Section~\ref{sec:3.1}, we use the human-labeled emotion success rate (ESR) as the primary measure of emotional expressiveness. Unlike reward model evaluation, human ESR evaluation adopts a stricter criterion that requires clearly perceptible target emotions. This criterion reflects our objective of enhancing the perceptual salience of emotional expression rather than merely generating recognizable emotional cues. This criterion is applied uniformly across all TTS systems to ensure fair and consistent performance comparisons. To improve ESR reliability, each utterance is evaluated by two blinded annotators in randomized order, with independent adjudication of disagreements as detailed in Appendix~\ref{app:Evaluation Protocol}.

\paragraph{Hyper-parameters.}

In the SFT stage, we fine-tune vanilla Emotion2vec and Qwen2.5-Omni for 20 epochs using a batch size of 4 and a learning rate of $1 \times 10^{-5}$ on 4 NVIDIA A800 GPUs.
In the GRPO stage, we optimize the backbone models with a global batch size of 32 and a learning rate of $1 \times 10^{-6}$ on 2 NVIDIA A800 GPUs. These settings are shared across models in each training stage.

\begin{table*}[t]
\centering
\small
\caption{
Comparison of the backbone models, their GRPO variants trained with
different emotion reward models, and representative open-source and commercial TTS systems in terms of speech quality and emotional expressiveness. We report word error rate (WER), speaker similarity (SS), DNSMOS (MOS\_D), and UTMOSv2 (MOS\_U) for speech naturalness. E-SIM (\%) measures the cosine similarity between Emotion2vec embeddings of each synthesized utterance and its corresponding prompt audio. E2V-Acc (\%) denotes the percentage of utterances whose Emotion2vec prediction matches the target emotion, while ESR (\%) is determined by human evaluation.
}
\label{tab:main-results}
\vspace{0.1in}

\setlength{\tabcolsep}{5pt}
\renewcommand{\arraystretch}{1.05}

\begin{tabular}{@{}lccccccc@{}}
\toprule
\multirow{2}{*}{\textbf{Model}}
& \multicolumn{4}{c}{\textbf{Speech Quality}}
& \multicolumn{3}{c}{\textbf{Emotion Expressiveness}} \\
\cmidrule(lr){2-5}
\cmidrule(l){6-8}
& \textbf{WER}$\downarrow$
& \textbf{SS}$\uparrow$
& \textbf{MOS\_D}$\uparrow$
& \textbf{MOS\_U}$\uparrow$
& \textbf{E-SIM}$\uparrow$
& \textbf{E2V-Acc}$\uparrow$
& \textbf{ESR}$\uparrow$ \\
\midrule

CosyVoice2-0.5B
& 3.24 & 45.4 & \textbf{3.90} & \textbf{3.48}
& 95.8 & 46.3 & 61.5 \\

\quad + Emotion2vec
& 3.22 & \textbf{50.9} & 3.87 & 3.19
& \textbf{96.0} & \textbf{85.8} & 79.3 \\

\quad + Qwen2.5-Omni
& 3.18 & 46.8 & 3.87 & 3.29
& 95.8 & 56.5 & 32.2 \\

\quad + Qwen2.5-Omni-SER (Ours)
& \textbf{3.15} & 48.9 & 3.85 & 3.21
& 95.9 & 80.8 & \textbf{91.1} \\

\midrule

CosyVoice3-0.5B
& 4.01 & 48.8 & \textbf{3.91} & \textbf{3.47}
& 96.0 & 35.8 & 56.7 \\

\quad + Emotion2vec
& 2.98 & 50.2 & 3.84 & 3.16
& 96.0 & \textbf{96.1} & 83.7 \\

\quad + Qwen2.5-Omni
& 3.00 & 50.2 & 3.62 & 3.00
& 96.0 & 75.1 & 74.9 \\

\quad + Qwen2.5-Omni-SER (Ours)
& \textbf{2.79} & \textbf{50.9} & 3.89 & 3.25
& \textbf{96.1} & 82.0 & \textbf{91.7} \\

\midrule

IndexTTS2
& 3.48 & 60.9 & 3.75 & 3.08
& 96.1 & 50.6 & 60.5 \\

GPT-4o-TTS
& 2.99 & -- & 3.82 & 3.56
& -- & 45.5 & 41.2 \\

Gemini-2.5-Pro
& 2.83 & -- & 4.06 & 3.63
& -- & 50.4 & 77.7 \\

\bottomrule
\end{tabular}
\end{table*}

\subsection{Experimental Results}
\label{sec:5.2}
\subsubsection{Main Results}
Table~\ref{tab:main-results} compares \textsc{Dr.EMO} with the original backbones, alternative emotion reward models, and representative open-source and commercial TTS systems. \textsc{Dr.EMO} achieves the highest human-labeled ESR on both backbones, reaching 91.1\% on CosyVoice2 and 91.7\% on CosyVoice3, corresponding to improvements of 29.6 and 35.0 percentage points over their original checkpoints. Compared with the GRPO variants using vanilla Qwen2.5-Omni, the adapted reward model improves ESR by 58.9 and 16.8 percentage points, respectively. These comparisons highlight the contribution of reward de-biasing beyond the choice of the underlying SER architecture.

These gains are accompanied by lower WER and higher speaker similarity, but a moderate decrease in UTMOSv2 and a slight decrease in DNSMOS, a trade-off also reported in prior expressive TTS studies~\citep{feng-etal-2026-rectifying,lin2026emolipolistwisepreferenceoptimization}. Given the sensitivity of automatic MOS prediction to unseen systems and acoustic distributions~\citep{huang2024voicemoschallenge2024speech}, these score reductions may not translate directly into an equivalent degradation in human-perceived naturalness. Our additional human MOS evaluation in Appendix~\ref{app:human_mos} reveals comparable mean naturalness ratings between the original and \textsc{Dr.EMO}-trained variants. Overall, \textsc{Dr.EMO} improves emotional expressiveness while largely preserving content fidelity, speaker identity, and human-perceived naturalness.

Despite these improvements, SER-based evaluation metrics do not consistently reflect human judgments. For CosyVoice2, the Emotion2vec-reward variant achieves a higher E2V-Acc than \textsc{Dr.EMO} ($85.8\%$ vs.\ $80.8\%$), yet its human-labeled ESR is considerably lower ($79.3\%$ vs.\ $91.1\%$). A similar ranking reversal appears on CosyVoice3, where Emotion2vec reaches $96.1\%$ E2V-Acc compared with $82.0\%$ for \textsc{Dr.EMO}, despite lower ESR. This shows that stronger agreement with Emotion2vec does not necessarily indicate stronger human-perceived emotional expression. E-SIM shows a different limitation, remaining tightly clustered between $95.8$ and $96.1$ across systems even when ESR varies substantially. For example, among the CosyVoice2 variants, ESR ranges from 32.2\% to 91.1\% while E-SIM changes by only 0.2 points, indicating its limited discriminative ability across systems. Together, these results highlight the limitations of both classification-based and embedding-based automatic emotion metrics, underscoring the importance of human evaluation for emotional expressiveness. Moreover, adapting the same Qwen2.5-Omni architecture to synthesized speech substantially improves downstream ESR on both TTS backbones, suggesting that effective emotion reward optimization depends not only on the underlying SER architecture but also on the alignment of emotion rewards with human judgments.

Beyond comparisons within each backbone, \textsc{Dr.EMO} achieves higher ESR than the other evaluated TTS systems. The \textsc{Dr.EMO}-trained CosyVoice2 and CosyVoice3 models exceed all external baselines in ESR, and the CosyVoice3 variant also attains the lowest WER among all systems reported in Table~\ref{tab:main-results}. These results demonstrate that \textsc{Dr.EMO} enhances emotional expressiveness while maintaining competitive content fidelity and speech naturalness.

\subsubsection{Emotion-wise Expressiveness across TTS Systems}
\begin{figure}[t]
    \centering
    \begin{tikzpicture}
    \begin{axis}[
        width=0.91\linewidth,
        height=0.38\linewidth,
        xmin=-0.5, xmax=6.5,
        ymin=-0.5, ymax=4.5,
        y dir=reverse,
        enlargelimits=false,
        % 完整四边黑色外框
        axis lines=box,
        axis line style={
            draw=black,
            line width=0.6pt
        },
        % 只在上边和左边添加向外突出的刻度
        xtick pos=top,
        ytick pos=left,
        xtick align=outside,
        ytick align=outside,
        major tick length=2.5pt,
        tick style={
            draw=black,
            line width=0.6pt
        },
        xticklabel pos=top,
        yticklabel pos=left,
        axis on top,
        % axis x line*=top,
        % axis y line*=left,
        % axis line style={draw=none},
        xticklabel pos=upper,
        % tick style={draw=none},
        xtick={0,1,2,3,4,5,6},
        xticklabels={
            CosyVoice2,
            CosyVoice2$^{*}$,
            CosyVoice3,
            CosyVoice3$^{*}$,
            IndexTTS2,
            GPT-4o-TTS,
            Gemini-2.5-Pro,
        },
        ytick={0,1,2,3,4},
        yticklabels={
            Ang.,
            Hap.,
            Neu.,
            Sad,
            Sur.
        },
        xticklabel style={
            font=\scriptsize,
            anchor=base,
            yshift=2mm
        },
        yticklabel style={
            font=\scriptsize,
            text width=1.45cm,
            align=left,
            anchor=base,
            xshift=-1mm,
            yshift=-1mm,
            inner sep=0pt
        },
        colorbar,
        % colorbar style={
        %     width=2.5mm,
        %     ytick={0,20,40,60,80,100},
        %     yticklabel style={font=\scriptsize},
        %     ylabel={Emotion-wise ESR (\%)},
        %     ylabel style={font=\scriptsize},
        %     axis line style={
        %         draw=black,
        %         line width=0.6pt
        %     },
        %     ytick pos=right,
        %     ytick align=outside,
        %     % axis line style={draw=none},
        %     % tick style={draw=none},
        % },
        colorbar style={
            width=2.5mm,
            ytick={0,20,40,60,80,100},
            yticklabel={
                $\mathsf{
                    \pgfmathprintnumber[
                        fixed,
                        precision=0,
                        assume math mode=true
                    ]{\tick}
                }$
            },
            yticklabel style={
                font=\scriptsize
            },
            ylabel={Emotion-wise human-labeled ESR (\%)},
            ylabel style={
                font=\scriptsize
            },
            axis line style={
                draw=black,
                line width=0.6pt
            },
            ytick pos=right,
            ytick align=outside,
        },
        point meta min=0,
        point meta max=100,
        colormap={salmonreds}{
            rgb255(0.00cm)=(255,255,255);
            rgb255(0.15cm)=(255,246,244);
            rgb255(0.30cm)=(254,229,225);
            rgb255(0.50cm)=(253,203,196);
            rgb255(0.70cm)=(252,174,164);
            rgb255(0.85cm)=(251,149,138);
            rgb255(1.00cm)=(250,128,114)
        }
    ]
    \addplot[
        matrix plot*,
        mesh/cols=7,
        mesh/ordering=x varies,
        point meta=explicit,
        draw=white,
        line width=0.5pt,
        % nodes near coords={
        %     \pgfmathprintnumber[
        %         fixed,
        %         precision=1,
        %         zerofill
        %     ]{\pgfplotspointmeta}
        % },
        nodes near coords={
            $\mathsf{
                \pgfmathprintnumber[
                    fixed,
                    precision=1,
                    zerofill,
                    assume math mode=true
                ]{\pgfplotspointmeta}
            }$
        },
        every node near coord/.append style={
            font=\scriptsize,
            text=black,
            anchor=center,
            inner sep=0pt
        },
    ] table[meta=esr] {
        x  y  esr
        % Angry
        0  0  77.5
        1  0  94.5
        2  0  74.5
        3  0  97.5
        4  0  99.5
        5  0  95.5
        6  0  91.0
        
        % Happy
        0  1  34.0
        1  1  75.0
        2  1  14.0
        3  1  74.5
        4  1   7.5
        5  1   7.5
        6  1  59.5
        
        % Neutral
        0  2  97.0
        1  2  96.5
        2  2  98.0
        3  2  98.0
        4  2  97.5
        5  2  65.5
        6  2  85.0

        % Sad
        0  3  48.0
        1  3  90.5
        2  3  66.0
        3  3  91.5
        4  3  61.0
        5  3  12.5
        6  3  84.0

        % Surprised
        0  4  51.0
        1  4  99.0
        2  4  31.0
        3  4  97.0
        4  4  37.0
        5  4  25.0
        6  4  69.0
    };
    \end{axis}
    \end{tikzpicture}
    \caption{
    Emotion-wise human-labeled ESR (\%) for the official CosyVoice2 and CosyVoice3 backbones, representative open-source and commercial TTS models, and our Dr.EMO-trained variants. CosyVoice2$^{*}$ and CosyVoice3$^{*}$ denote models post-trained with \textsc{Dr.EMO}, which uses Qwen2.5-Omni-SER as the emotion reward model. Darker colors indicate better emotional expressiveness.
    }
    \label{fig:emotion-heatmap}
\end{figure}
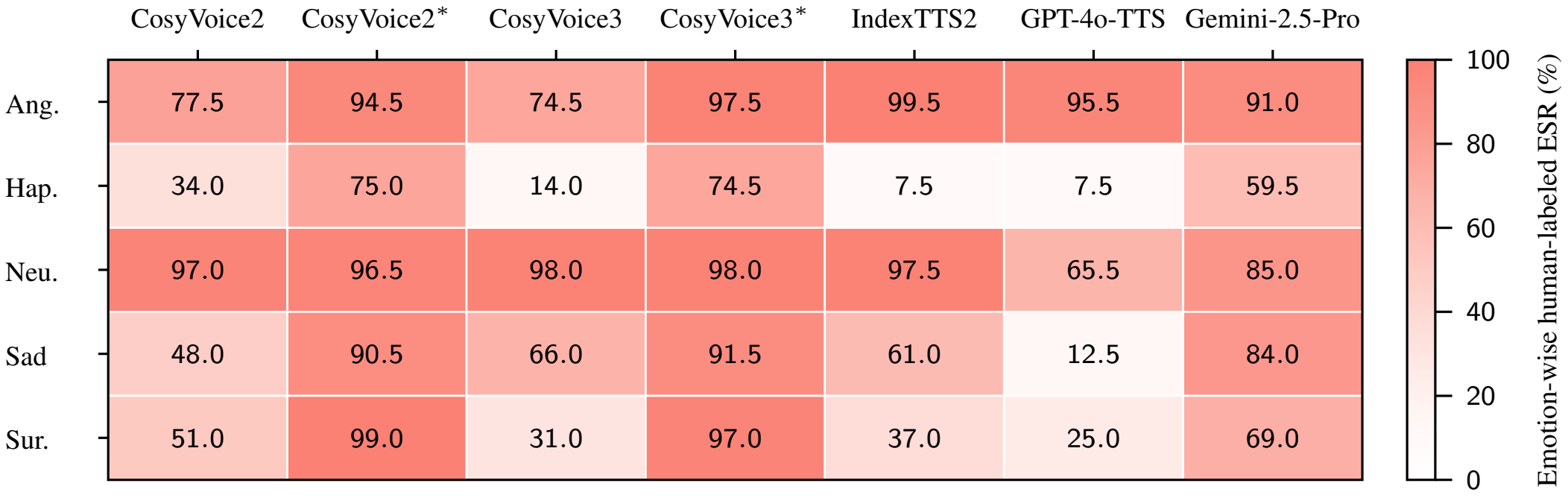

Figure~\ref{fig:emotion-heatmap} compares emotion-wise ESR across the official backbones, the backbones post-trained with \textsc{Dr.EMO}, and representative open-source and commercial TTS systems. \textsc{Dr.EMO} improves expressiveness across all non-neutral emotions while maintaining the already high ESR on neutral speech. Notably, CosyVoice3 achieves ESR improvements of 60.5 and 66.0 percentage points on happy and surprised speech, respectively, which are its weakest categories before optimization.
Despite differences in their initial performance, the two backbones exhibit similar emotion-wise ESR profiles after training, suggesting that the benefits of reward de-biasing extend across backbone models. Consistent with these quantitative improvements, the \textsc{Dr.EMO}-trained models produce substantially more explicit and recognizable emotional speech than the official backbones.

Compared with IndexTTS2, GPT-4o-TTS, and Gemini-2.5-Pro, the \textsc{Dr.EMO}-trained models achieve stronger overall emotional expressiveness and more consistent performance across emotion categories. These results complement the aggregate ESR in Table~\ref{tab:main-results}, showing that the overall improvements extend across multiple emotions rather than being concentrated in a single category. To further examine the acoustic changes associated with these improvements, Appendix~\ref{app:case study} provides matched mel-spectrogram analyses of prosodic  characteristics beyond overall energy differences.

\section{Generalization Analysis}
\label{sec:generalization}

\subsection{Generalization of De-biased Reward Model}
\label{sec:SER Generalization}
A reliable emotion reward model should transfer to synthesized speech from unseen TTS systems. Previous studies have reported limited out-of-domain generalization of Emotion2vec~\citep{lin2026emolipolistwisepreferenceoptimization,ge2026emotion}. We therefore examine whether our de-biased reward model can accurately recognize emotions in speech generated by unseen TTS systems.

\definecolor{uyellow}{RGB}{253,186,107}
\definecolor{ured}{RGB}{235,096,070}
\definecolor{ublue}{RGB}{076,135,220} 

\begin{figure}[t]
    \centering
    \begin{tikzpicture}
        \begin{axis}[
            width=\linewidth,
            height=0.35\linewidth,
            ybar,
            bar width=14pt,
            enlarge x limits=0.14,
            ymin=0,
            ymax=110,
            ytick={0,20,40,60,80,100},
            symbolic x coords={Ang.,Hap.,Neu.,Sad,Sur.},
            xtick=data,
            enlarge x limits=0.11,
            axis lines=box,
            axis line style={
                draw=black,
                line width=0.8pt
            },
            axis background/.style={
                fill=white
            },
            ymajorgrids=true,
            xmajorgrids=false,
            major grid style={
                draw=gray!30,
                dashed,
                line width=0.45pt
            },
            tick style={draw=none},
            minor tick num=0,
            grid style={gray!15},
            xticklabel style={font=\scriptsize},
            yticklabel style={font=\scriptsize},
            ylabel style={font=\scriptsize},
            point meta=explicit symbolic,
            nodes near coords={\pgfplotspointmeta},
            every node near coord/.append style={
                font=\tiny,
                anchor=south,
                inner sep=0.5pt
            },
            legend style={
                at={(0.5,1.02)},
                anchor=south,
                legend columns=3,
                draw=none,
                font=\scriptsize,
                column sep=4pt
            }
        ]

        % Emotion2vec
        \addplot[
            area legend,
            draw=ured!80,
            fill=ured!50,
            line width=0.6pt,
            bar shift=-19pt
        ] coordinates {
            (Ang.,96.5) [96.5]
            (Hap.,65.8) [65.8]
            (Neu.,63.0) [63.0]
            (Sad,46.5)  [46.5]
            (Sur.,12.5) [12.5]
        };
        \addlegendentry{Emotion2vec}

        % Vanilla Qwen-2.5-Omni
        \addplot[
            area legend,
            draw=uyellow!80,
            fill=uyellow!50,
            line width=0.6pt,
            bar shift=0pt
        ] coordinates {
            (Ang.,28.5) [28.5]
            (Hap.,2.68) [2.68]
            (Neu.,90.0) [90.0]
            (Sad,2.0)   [2.0]
            (Sur.,4.0)  [4.0]
        };
        \addlegendentry{Qwen2.5-Omni}

        % Qwen-2.5-Omni-SER
        \addplot[
            area legend,
            draw=ublue!80,
            fill=ublue!50,
            line width=0.6pt,
            bar shift=19pt
        ] coordinates {
            (Ang.,100.0) [100.0]
            (Hap.,57.7)  [57.7]
            (Neu.,92.5)  [92.5]
            (Sad,73.0)   [73.0]
            (Sur.,80.5)  [80.5]
        };
        \addlegendentry{Qwen2.5-Omni-SER}
        \draw[
            black,
            line width=0.8pt
        ]
        (rel axis cs:0,0) -- (rel axis cs:1,0);
        \end{axis}
        \node[
            rotate=90,
            font=\scriptsize,
            anchor=center
        ] at ([xshift=6mm]current axis.east)
        {Emotion Consistency (\%)};
    \end{tikzpicture}

    \caption{
        Emotion-wise generalization of emotion reward models on the human-labeled \textit{Positive} subset of speech synthesized by IndexTTS2, GPT-4o-TTS, and Gemini-2.5-Pro. This subset retains only utterances judged by annotators to successfully express the target emotion. Emotion consistency is the percentage of predictions matching the target emotion. Higher is better.
    }
    \label{fig:ood-rm-generalization}
\end{figure}
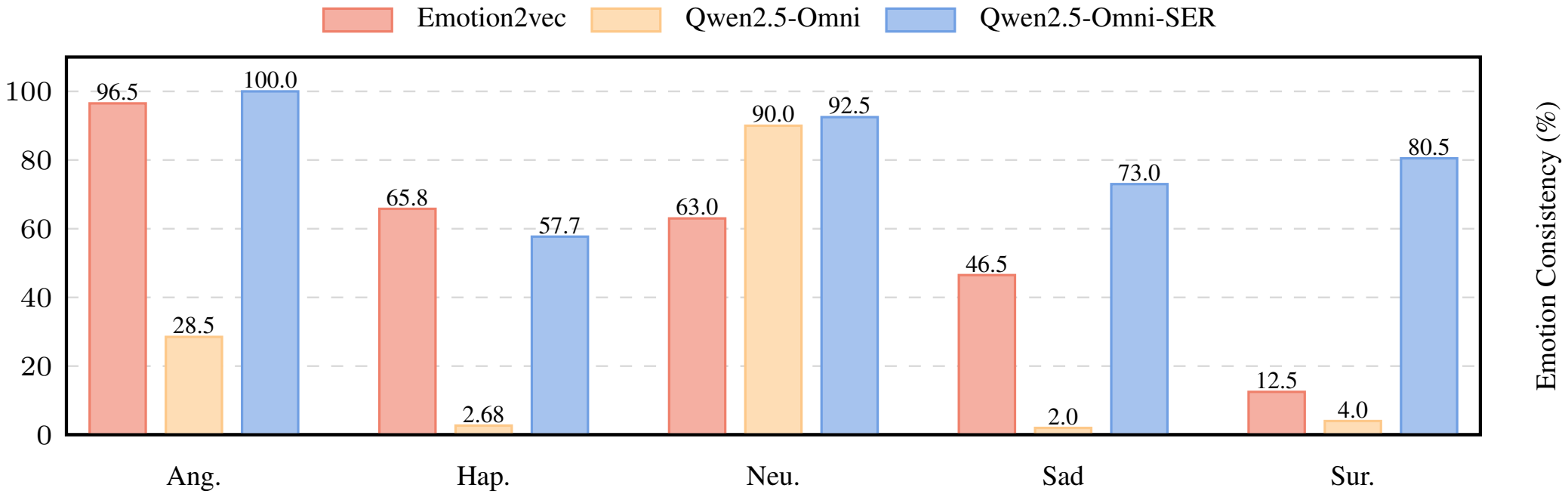

We construct an out-of-domain test set using speech generated by IndexTTS2, GPT-4o-TTS, and Gemini-2.5-Pro in Table~\ref{tab:main-results}. None of these systems contributes speech to reward model training. Following the human ESR criterion described in Section~\ref{sec:5.1}, we retain up to $200$ utterances per emotion from the human-labeled Positive subset. Since only 149 \textit{happy} utterances satisfy this criterion, the resulting test set contains 949 utterances. This positive-only evaluation isolates conditional emotion-recognition accuracy from generation failures. We evaluate Emotion2vec, vanilla Qwen2.5-Omni, and Qwen2.5-Omni-SER without further adaptation, and measure emotion consistency as the percentage of predictions matching the human-labeled target emotion.

Figure~\ref{fig:ood-rm-generalization} shows that Qwen2.5-Omni-SER achieves $81.98\%$ sample-weighted overall consistency, compared with $56.38\%$ for Emotion2vec. It outperforms vanilla Qwen2.5-Omni in all five emotion categories and achieves the highest consistency in four. It achieves substantial gains over Emotion2vec on sad and surprised speech, reaching $73.0\%$ and $80.5\%$, respectively. Qwen2.5-Omni-SER underperforms Emotion2vec on happy speech ($57.7\%$ vs. $65.8\%$), indicating a remaining category-specific limitation. Nevertheless, despite using synthesized speech from only CosyVoice2 for reward de-biasing, Qwen2.5-Omni-SER demonstrates substantial cross-generator transfer in recognizing emotional expressions from previously unseen TTS systems. Further evaluation on unsuccessful emotional expressions and more diverse synthesis conditions is needed to fully characterize its generalization capabilities across different TTS architectures.

\subsection{General TTS Capabilities Retention}
\label{sec:6.2}
Beyond reward model generalization, we evaluate whether \textsc{Dr.EMO} preserves the general TTS capabilities of the policy on out-of-domain benchmarks. We evaluate the official CosyVoice2, CosyVoice3, and their \textsc{Dr.EMO}-trained checkpoints on the English subsets of Seed-TTS-Eval\footnote{\url{https://github.com/BytedanceSpeech/seed-tts-eval}} and CV3-Eval~\citep{du2025cosyvoice} without any additional fine-tuning procedures. Following their protocols, WER is computed using Whisper-Large-V3 for both benchmarks. Seed-TTS-Eval measures speaker similarity using WavLM-large, whereas CV3-Eval uses ERes2Net~\citep{chen2024eres2netv2boostingshortdurationspeaker}
embeddings and additionally evaluates audio quality with
DNSMOS~\citep{DBLP:conf/icassp/ReddyGC21}. We omit the official
CV3-Eval emotional voice cloning metric because it relies on Emotion2vec~\citep{ma2024emotion2vec}, which is not reliably aligned with human judgments of synthesized speech as demonstrated in Section~\ref{sec:3.1}. These benchmarks complement our emotional TTS evaluation by evaluating synthesis quality across diverse linguistic and acoustic conditions.

As shown in Table~\ref{tab:ood-results}, \textsc{Dr.EMO} broadly preserves general synthesis quality across both backbones. WER consistently decreases across zero-shot TTS, voice conversion, and cross-lingual synthesis. On Seed-TTS-Eval, both models achieve lower WER with comparable speaker similarity. On CV3-Eval, CosyVoice2 reduces WER by $0.75$ and $1.50$ percentage points on TTS-EN and cross-lingual synthesis, respectively, while slightly improving speaker similarity. CosyVoice3 also achieves lower WER in both settings, with minor decreases in speaker similarity.

Table~\ref{tab:cv3-hard-results} further evaluates the hard subsets of CV3-Eval. On hard TTS-EN, WER decreases from $14.3\%$ to $13.7\%$ for CosyVoice2 and from $10.19\%$ to $7.88\%$ for CosyVoice3. On cross-lingual synthesis, CosyVoice2 achieves lower WER, whereas CosyVoice3 exhibits a slight increase from $5.86\%$ to $6.05\%$. Speaker similarity decreases slightly on TTS-EN but improves in cross-lingual synthesis for both backbones, while DNSMOS changes remain within $0.01$. The improvements in WER across most evaluation settings further suggest that emotion reward optimization does not necessarily compromise the linguistic fidelity of synthesized speech. Together with the emotional expressiveness gains in Section~\ref{sec:5.2}, these results demonstrate that \textsc{Dr.EMO} largely preserves general TTS capabilities across standard and challenging settings.

\begin{table*}[t]
\centering
\small
\caption{
Out-of-domain evaluation on the English subsets of Seed-TTS-Eval and CV3-Eval. CosyVoice2$^{*}$ and CosyVoice3$^{*}$ denote models post-trained with Dr.EMO, which uses Qwen2.5-
Omni-SER as the emotion reward model. Seed-TTS-Eval includes zero-shot TTS (TTS-EN) and zero-shot voice conversion (VC-EN), while CV3-Eval includes zero-shot synthesis (TTS-EN) and cross-lingual synthesis to English (X-ling.\ $\rightarrow$ EN). MOS\_D denotes the DNSMOS score.
}
\label{tab:ood-results}
\vspace{0.1in}
\setlength{\tabcolsep}{3.5pt}
\begin{tabular}{lcccccccccc}
\toprule
\multirow{3}{*}{\textbf{Model}}
& \multicolumn{4}{c}{\textbf{Seed-TTS-Eval}}
& \multicolumn{6}{c}{\textbf{CV3-Eval}} \\
\cmidrule(lr){2-5}
\cmidrule(lr){6-11}
& \multicolumn{2}{c}{\textbf{TTS-EN}}
& \multicolumn{2}{c}{\textbf{VC-EN}}
& \multicolumn{3}{c}{\textbf{TTS-EN}}
& \multicolumn{3}{c}{\textbf{X-ling.\ $\rightarrow$ EN}} \\
\cmidrule(lr){2-3}
\cmidrule(lr){4-5}
\cmidrule(lr){6-8}
\cmidrule(lr){9-11}
& \textbf{WER}$\downarrow$
& \textbf{SS}$\uparrow$
& \textbf{WER}$\downarrow$
& \textbf{SS}$\uparrow$
& \textbf{WER}$\downarrow$
& \textbf{SS}$\uparrow$
& \textbf{MOS\_D}$\uparrow$
& \textbf{WER}$\downarrow$
& \textbf{SS}$\uparrow$
& \textbf{MOS\_D}$\uparrow$ \\
\midrule
CosyVoice2
& 3.67 & 64.5
& 3.96 & 64.7
& 7.68 & 70.3 & 3.86
& 10.49 & 70.6 & 3.82 \\

CosyVoice2$^{*}$
& 3.64 & 64.5
& 3.88 & 64.6
& 6.93 & 70.5 & 3.86
& 8.99 & 70.8 & 3.83 \\
\midrule
CosyVoice3
& 2.36 & 68.3
& 2.29 & 68.8
& 5.02 & 74.3 & 3.83
& 4.22 & 64.5 & 3.81 \\

CosyVoice3$^{*}$
& 2.21 & 68.6
& 2.14 & 68.6
& 4.93 & 73.8 & 3.82
& 3.78 & 64.2 & 3.80 \\
\bottomrule
\end{tabular}
\end{table*}

\begin{table*}[t]
\centering
\small
\caption{
Evaluation results on the hard subsets of CV3-Eval. CosyVoice2$^{*}$ and CosyVoice3$^{*}$ denote models post-trained with \textsc{Dr.EMO}, which uses Qwen2.5-Omni-SER as the emotion reward model.
}
\label{tab:cv3-hard-results}

\vspace{0.1in}
\setlength{\tabcolsep}{3.5pt}

\begin{tabular}{lcccccc}
\toprule

\multirow{2}{*}{\textbf{Model}}
& \multicolumn{3}{c}{\textbf{TTS-EN (Hard)}}
& \multicolumn{3}{c}{
    \textbf{X-ling. $\rightarrow$ EN (Hard)}
  } \\

\cmidrule(lr){2-4}
\cmidrule(lr){5-7}

& \textbf{WER}$\downarrow$
& \textbf{SS}$\uparrow$
& \textbf{MOS\_D}$\uparrow$
& \textbf{WER}$\downarrow$
& \textbf{SS}$\uparrow$
& \textbf{MOS\_D}$\uparrow$ \\

\midrule

CosyVoice2
& 14.3 & 70.5 & 3.96
& 11.5 & 70.3 & 3.93 \\

CosyVoice2$^{*}$
& 13.7 & 69.5 & 3.95
& 10.2 & 70.4 & 3.94 \\

\midrule

CosyVoice3
& 10.19 & 74.8 & 3.96
& 5.86 & 64.5 & 3.95 \\

CosyVoice3$^{*}$
& 7.88 & 74.4 & 3.95
& 6.05 & 64.7 & 3.96 \\

\bottomrule
\end{tabular}
\end{table*}

\section{Conclusions}
In this work, we present \textsc{Dr.EMO} to address the misalignment between SER-based emotion rewards and human judgments of synthesized speech. We curate an open-source, human-verified synthesized speech dataset with explicit emotional expression and develop a de-biased reward model tailored to synthesized speech. \textsc{Dr.EMO} integrates this reward model into multi-objective GRPO for emotional TTS training. Experiments demonstrate state-of-the-art emotional expressiveness among the evaluated systems while preserving general TTS capabilities. These findings highlight the importance of reliable reward modeling for aligning emotional speech generation with human perception.

\subsection*{AI use statement}
We used ChatGPT to assist with writing and language polishing of the manuscript. We did not use generative AI for other research tasks requiring disclosure. The authors reviewed and edited all
AI-assisted text to ensure its accuracy and consistency with the research findings, and take full responsibility for the final content of the paper, including its claims and conclusions.

\bibliography{iclr2027_conference}

@article{wang2025rrpo,
  title={RRPO: Robust Reward Policy Optimization for LLM-based Emotional TTS},
  author={Wang, Cong and Gao, Changfeng and Xiang, Yang and Du, Zhihao and An, Keyu and Zhao, Han and Chen, Qian and Li, Xiangang and Gao, Yingming and Li, Ya},
  journal={arXiv preprint arXiv:2512.04552},
  year={2025}
}

@article{gao2025differentiable,
  title={Differentiable Reward Optimization for LLM based TTS system},
  author={Gao, Changfeng and Du, Zhihao and Zhang, Shiliang},
  journal={arXiv preprint arXiv:2507.05911},
  year={2025}
}

@inproceedings{hussain2025koel,
    title = "Koel-{TTS}: Enhancing {LLM} based Speech Generation with Preference Alignment and Classifier Free Guidance",
    author = "Hussain, Shehzeen Samarah  and
      Neekhara, Paarth  and
      Yang, Xuesong  and
      Casanova, Edresson  and
      Ghosh, Subhankar  and
      Fejgin, Roy  and
      Desta, Mikyas T.  and
      Valle, Rafael  and
      Li, Jason",
    editor = "Christodoulopoulos, Christos  and
      Chakraborty, Tanmoy  and
      Rose, Carolyn  and
      Peng, Violet",
    booktitle = "Proceedings of the 2025 Conference on Empirical Methods in Natural Language Processing",
    month = nov,
    year = "2025",
    address = "Suzhou, China",
    publisher = "Association for Computational Linguistics",
    url = "https://aclanthology.org/2025.emnlp-main.1076/",
    doi = "10.18653/v1/2025.emnlp-main.1076",
    pages = "21219--21234",
    ISBN = "979-8-89176-332-6"
}

@inproceedings{tian2025preference,
  title={Preference alignment improves language model-based tts},
  author={Tian, Jinchuan and Zhang, Chunlei and Shi, Jiatong and Zhang, Hao and Yu, Jianwei and Watanabe, Shinji and Yu, Dong},
  booktitle={ICASSP 2025-2025 IEEE International Conference on Acoustics, Speech and Signal Processing (ICASSP)},
  pages={1--5},
  year={2025},
  organization={IEEE}
}

@inproceedings{zhang2025advancing,
  title={Advancing zero-shot text-to-speech intelligibility across diverse domains via preference alignment},
  author={Zhang, Xueyao and Wang, Yuancheng and Wang, Chaoren and Li, Ziniu and Chen, Zhuo and Wu, Zhizheng},
  booktitle={Proceedings of the 63rd Annual Meeting of the Association for Computational Linguistics (Volume 1: Long Papers)},
  pages={12251--12270},
  year={2025}
}

@inproceedings{gao2025emo,
  title={Emo-dpo: Controllable emotional speech synthesis through direct preference optimization},
  author={Gao, Xiaoxue and Zhang, Chen and Chen, Yiming and Zhang, Huayun and Chen, Nancy F},
  booktitle={ICASSP 2025-2025 IEEE International Conference on Acoustics, Speech and Signal Processing (ICASSP)},
  pages={1--5},
  year={2025},
  organization={IEEE}
}

@article{chen2024enhancing,
  title={Enhancing zero-shot text-to-speech synthesis with human feedback},
  author={Chen, Chen and Hu, Yuchen and Wu, Wen and Wang, Helin and Chng, Eng Siong and Zhang, Chao},
  journal={arXiv preprint arXiv:2406.00654},
  year={2024}
}

@article{hu2024robust,
  title={Robust zero-shot text-to-speech synthesis with reverse inference optimization},
  author={Hu, Yuchen and Chen, Chen and Wang, Siyin and Chng, Eng Siong and Zhang, Chao},
  journal={arXiv preprint arXiv:2407.02243},
  year={2024}
}

@article{du2025cosyvoice,
  title={Cosyvoice 3: Towards in-the-wild speech generation via scaling-up and post-training},
  author={Du, Zhihao and Gao, Changfeng and Wang, Yuxuan and Yu, Fan and Zhao, Tianyu and Wang, Hao and Lv, Xiang and Wang, Hui and Ni, Chongjia and Shi, Xian and others},
  journal={arXiv preprint arXiv:2505.17589},
  year={2025}
}

@article{anastassiou2024seed,
  title={Seed-tts: A family of high-quality versatile speech generation models},
  author={Anastassiou, Philip and Chen, Jiawei and Chen, Jitong and Chen, Yuanzhe and Chen, Zhuo and Chen, Ziyi and Cong, Jian and Deng, Lelai and Ding, Chuang and Gao, Lu and others},
  journal={arXiv preprint arXiv:2406.02430},
  year={2024}
}

@article{chen2026flexivoice,
  title={FlexiVoice: Enabling Flexible Style Control in Zero-Shot TTS with Natural Language Instructions},
  author={Chen, Dekun and Zhang, Xueyao and Wang, Yuancheng and Dai, Kenan and Ma, Li and Wu, Zhizheng},
  journal={arXiv preprint arXiv:2601.04656},
  year={2026}
}

@article{gao2025explore,
  title={Explore the Reinforcement Learning for the LLM based ASR and TTS system},
  author={Gao, Changfeng and Li, Yabin and An, Keyu and Gao, Zhifu and Du, Zhihao and Zhao, Han and Li, Xiangang},
  journal={arXiv preprint arXiv:2509.18569},
  year={2025}
}

@article{rafailov2023direct,
  title={Direct preference optimization: Your language model is secretly a reward model},
  author={Rafailov, Rafael and Sharma, Archit and Mitchell, Eric and Manning, Christopher D and Ermon, Stefano and Finn, Chelsea},
  journal={Advances in neural information processing systems},
  volume={36},
  pages={53728--53741},
  year={2023}
}

@article{shao2024deepseekmath,
  title={Deepseekmath: Pushing the limits of mathematical reasoning in open language models},
  author={Shao, Zhihong and Wang, Peiyi and Zhu, Qihao and Xu, Runxin and Song, Junxiao and Bi, Xiao and Zhang, Haowei and Zhang, Mingchuan and Li, YK and Wu, Yang and others},
  journal={arXiv preprint arXiv:2402.03300},
  year={2024}
}

@article{ge2026emotion,
  title={On the Emotion Understanding of Synthesized Speech},
  author={Ge, Yuan and Zhao, Haishu and Hao, Aokai and Zhang, Junxiang and Li, Bei and Liu, Xiaoqian and Wang, Chenglong and Wang, Jianjin and Zhou, Bingsen and Liu, Bingyu and others},
  journal={arXiv preprint arXiv:2603.16483},
  year={2026}
}

@inproceedings{xie2025towards,
    title = "Towards Controllable Speech Synthesis in the Era of Large Language Models: A Systematic Survey",
    author = "Xie, Tianxin  and
      Rong, Yan  and
      Zhang, Pengfei  and
      Wang, Wenwu  and
      Liu, Li",
    editor = "Christodoulopoulos, Christos  and
      Chakraborty, Tanmoy  and
      Rose, Carolyn  and
      Peng, Violet",
    booktitle = "Proceedings of the 2025 Conference on Empirical Methods in Natural Language Processing",
    month = nov,
    year = "2025",
    address = "Suzhou, China",
    publisher = "Association for Computational Linguistics",
    url = "https://aclanthology.org/2025.emnlp-main.40/",
    doi = "10.18653/v1/2025.emnlp-main.40",
    pages = "764--791",
    ISBN = "979-8-89176-332-6"
}

@article{tan2021survey,
  title={A survey on neural speech synthesis},
  author={Tan, Xu and Qin, Tao and Soong, Frank and Liu, Tie-Yan},
  journal={arXiv preprint arXiv:2106.15561},
  year={2021}
}

@article{sisman2020overview,
  title={An overview of voice conversion and its challenges: From statistical modeling to deep learning},
  author={Sisman, Berrak and Yamagishi, Junichi and King, Simon and Li, Haizhou},
  journal={IEEE/ACM transactions on audio, speech, and language processing},
  volume={29},
  pages={132--157},
  year={2020},
  publisher={IEEE}
}

@article{mohammadi2017overview,
  title={An overview of voice conversion systems},
  author={Mohammadi, Seyed Hamidreza and Kain, Alexander},
  journal={Speech Communication},
  volume={88},
  pages={65--82},
  year={2017},
  publisher={Elsevier}
}

@article{du2024cosyvoice,
  title={Cosyvoice 2: Scalable streaming speech synthesis with large language models},
  author={Du, Zhihao and Wang, Yuxuan and Chen, Qian and Shi, Xian and Lv, Xiang and Zhao, Tianyu and Gao, Zhifu and Yang, Yexin and Gao, Changfeng and Wang, Hui and others},
  journal={arXiv preprint arXiv:2412.10117},
  year={2024}
}

@inproceedings{chen2025f5,
  title={F5-tts: A fairytaler that fakes fluent and faithful speech with flow matching},
  author={Chen, Yushen and Niu, Zhikang and Ma, Ziyang and Deng, Keqi and Wang, Chunhui and Jian, Zhao and Yu, Kai and Chen, Xie},
  booktitle={Proceedings of the 63rd Annual Meeting of the Association for Computational Linguistics (Volume 1: Long Papers)},
  pages={6255--6271},
  year={2025}
}

@article{li2023styletts,
  title={Styletts 2: Towards human-level text-to-speech through style diffusion and adversarial training with large speech language models},
  author={Li, Yinghao Aaron and Han, Cong and Raghavan, Vinay and Mischler, Gavin and Mesgarani, Nima},
  journal={Advances in neural information processing systems},
  volume={36},
  pages={19594--19621},
  year={2023}
}

@article{ren2019fastspeech,
  title={Fastspeech: Fast, robust and controllable text to speech},
  author={Ren, Yi and Ruan, Yangjun and Tan, Xu and Qin, Tao and Zhao, Sheng and Zhao, Zhou and Liu, Tie-Yan},
  journal={Advances in neural information processing systems},
  volume={32},
  year={2019}
}

@article{ouyang2022training,
  title={Training language models to follow instructions with human feedback},
  author={Ouyang, Long and Wu, Jeffrey and Jiang, Xu and Almeida, Diogo and Wainwright, Carroll and Mishkin, Pamela and Zhang, Chong and Agarwal, Sandhini and Slama, Katarina and Ray, Alex and others},
  journal={Advances in neural information processing systems},
  volume={35},
  pages={27730--27744},
  year={2022}
}

@inproceedings{yang2025emovoice,
  title={Emovoice: Llm-based emotional text-to-speech model with freestyle text prompting},
  author={Yang, Guanrou and Yang, Chen and Chen, Qian and Ma, Ziyang and Chen, Wenxi and Wang, Wen and Wang, Tianrui and Yang, Yifan and Niu, Zhikang and Liu, Wenrui and others},
  booktitle={Proceedings of the 33rd ACM International Conference on Multimedia},
  pages={10748--10757},
  year={2025}
}

@inproceedings{zhou2026indextts2,
  title={Indextts2: A breakthrough in emotionally expressive and duration-controlled auto-regressive zero-shot text-to-speech},
  author={Zhou, Siyi and Zhou, Yiquan and He, Yi and Zhou, Xun and Wang, Jinchao and Deng, Wei and Shu, Jingchen},
  booktitle={Proceedings of the AAAI Conference on Artificial Intelligence},
  volume={40},
  pages={35139--35148},
  year={2026}
}

@inproceedings{ji2025controlspeech,
    title = "{C}ontrol{S}peech: Towards Simultaneous and Independent Zero-shot Speaker Cloning and Zero-shot Language Style Control",
    author = "Ji, Shengpeng  and
      Chen, Qian  and
      Wang, Wen  and
      Zuo, Jialong  and
      Fang, Minghui  and
      Jiang, Ziyue  and
      Huang, Hai  and
      Wang, Zehan  and
      Cheng, Xize  and
      Zheng, Siqi  and
      Zhao, Zhou",
    editor = "Che, Wanxiang  and
      Nabende, Joyce  and
      Shutova, Ekaterina  and
      Pilehvar, Mohammad Taher",
    booktitle = "Proceedings of the 63rd Annual Meeting of the Association for Computational Linguistics (Volume 1: Long Papers)",
    month = jul,
    year = "2025",
    address = "Vienna, Austria",
    publisher = "Association for Computational Linguistics",
    url = "https://aclanthology.org/2025.acl-long.346/",
    doi = "10.18653/v1/2025.acl-long.346",
    pages = "6966--6981",
    ISBN = "979-8-89176-251-0"
}

@inproceedings{chen2025emova,
  title={Emova: Empowering language models to see, hear and speak with vivid emotions},
  author={Chen, Kai and Gou, Yunhao and Huang, Runhui and Liu, Zhili and Tan, Daxin and Xu, Jing and Wang, Chunwei and Zhu, Yi and Zeng, Yihan and Yang, Kuo and others},
  booktitle={Proceedings of the Computer Vision and Pattern Recognition Conference},
  pages={5455--5466},
  year={2025}
}

@inproceedings{zhang2025vevo,
  author       = {Xueyao Zhang and Xiaohui Zhang and Kainan Peng and Zhenyu Tang and Vimal Manohar and Yingru Liu and Jeff Hwang and Dangna Li and Yuhao Wang and Julian Chan and Yuan Huang and Zhizheng Wu and Mingbo Ma},
  title        = {Vevo: Controllable Zero-Shot Voice Imitation with Self-Supervised Disentanglement},
  booktitle    = {{ICLR}},
  publisher    = {OpenReview.net},
  year         = {2025}
}

@article{an2024funaudiollm,
  title={Funaudiollm: Voice understanding and generation foundation models for natural interaction between humans and llms},
  author={An, Keyu and Chen, Qian and Deng, Chong and Du, Zhihao and Gao, Changfeng and Gao, Zhifu and Gu, Yue and He, Ting and Hu, Hangrui and Hu, Kai and others},
  journal={arXiv preprint arXiv:2407.04051},
  year={2024}
}

@inproceedings{agarwal2024policy,
  title={On-policy distillation of language models: Learning from self-generated mistakes},
  author={Agarwal, Rishabh and Vieillard, Nino and Zhou, Yongchao and Stanczyk, Piotr and Garea, Sabela Ramos and Geist, Matthieu and Bachem, Olivier},
  booktitle={The twelfth international conference on learning representations},
  year={2024}
}

@article{lu2025onpolicydistillation,
  author = {Kevin Lu and Thinking Machines Lab},
  title = {On-Policy Distillation},
  journal = {Thinking Machines Lab: Connectionism},
  year = {2025},
  note = {https://thinkingmachines.ai/blog/on-policy-distillation},
  doi = {10.64434/tml.20251026},
}

@article{chen2024vall,
  title={Vall-e 2: Neural codec language models are human parity zero-shot text to speech synthesizers},
  author={Chen, Sanyuan and Liu, Shujie and Zhou, Long and Liu, Yanqing and Tan, Xu and Li, Jinyu and Zhao, Sheng and Qian, Yao and Wei, Furu},
  journal={arXiv preprint arXiv:2406.05370},
  year={2024}
}

@inproceedings{wang2025maskgct,
  title={MaskGCT: Zero-Shot Text-to-Speech with Masked Generative Codec Transformer},
  author={Wang, Yuancheng and Zhan, Haoyue and Liu, Liwei and Zeng, Ruihong and Guo, Haotian and Zheng, Jiachen and Zhang, Qiang and Zhang, Xueyao and Zhang, Shunsi and Wu, Zhizheng},
  booktitle={The Thirteenth International Conference on Learning Representations},
  year={2025}
}

@article{chen2025neural,
  title={Neural codec language models are zero-shot text to speech synthesizers},
  author={Chen, Sanyuan and Wang, Chengyi and Wu, Yu and Zhang, Ziqiang and Zhou, Long and Liu, Shujie and Chen, Zhuo and Liu, Yanqing and Wang, Huaming and Li, Jinyu and others},
  journal={IEEE Transactions on Audio, Speech and Language Processing},
  volume={33},
  pages={705--718},
  year={2025},
  publisher={IEEE}
}

@inproceedings{nishimura2025hall,
  title={HALL-E: Hierarchical Neural Codec Language Model for Minute-Long Zero-Shot Text-to-Speech Synthesis},
  author={Nishimura, Yuto and Hirose, Takumi and Ohi, Masanari and Nakayama, Hideki and Inoue, Nakamasa},
  booktitle={The Thirteenth International Conference on Learning Representations},
  year={2025}
}

@inproceedings{lee2025ditto,
  title={DiTTo-TTS: Diffusion Transformers for Scalable Text-to-Speech without Domain-Specific Factors},
  author={Lee, Keon and Kim, Dong Won and Kim, Jaehyeon and Chung, Seungjun and Cho, Jaewoong},
  booktitle={The Thirteenth International Conference on Learning Representations},
  year={2025}
}

@inproceedings{ma2024emotion2vec,
  title={emotion2vec: Self-supervised pre-training for speech emotion representation},
  author={Ma, Ziyang and Zheng, Zhisheng and Ye, Jiaxin and Li, Jinchao and Gao, Zhifu and Zhang, Shiliang and Chen, Xie},
  booktitle={Findings of the Association for Computational Linguistics: ACL 2024},
  pages={15747--15760},
  year={2024}
}

@article{zhao2026stylebench,
  title={StyleBench: Evaluating Speech Language Models on Conversational Speaking Style Control},
  author={Zhao, Haishu and Hao, Aokai and Ge, Yuan and Hong, Zhenqiang and Xiao, Tong and Zhu, Jingbo},
  journal={arXiv preprint arXiv:2603.07599},
  year={2026}
}

@article{wang2025spark,
  title={Spark-tts: An efficient llm-based text-to-speech model with single-stream decoupled speech tokens},
  author={Wang, Xinsheng and Jiang, Mingqi and Ma, Ziyang and Zhang, Ziyu and Liu, Songxiang and Li, Linqin and Liang, Zheng and Zheng, Qixi and Wang, Rui and Feng, Xiaoqin and others},
  journal={arXiv preprint arXiv:2503.01710},
  year={2025}
}

@article{zhu2026omnivoice,
      title={OmniVoice: Towards Omnilingual Zero-Shot Text-to-Speech with Diffusion Language Models},
      author={Zhu, Han and Ye, Lingxuan and Kang, Wei and Yao, Zengwei and Guo, Liyong and Kuang, Fangjun and Han, Zhifeng and Zhuang, Weiji and Lin, Long and Povey, Daniel},
      journal={arXiv preprint arXiv:2604.00688},
      year={2026}
}

@misc{xu2025qwen25omnitechnicalreport,
      title={Qwen2.5-Omni Technical Report}, 
      author={Jin Xu and Zhifang Guo and Jinzheng He and Hangrui Hu and Ting He and Shuai Bai and Keqin Chen and Jialin Wang and Yang Fan and Kai Dang and Bin Zhang and Xiong Wang and Yunfei Chu and Junyang Lin},
      year={2025},
      eprint={2503.20215},
      archivePrefix={arXiv},
      primaryClass={cs.CL},
      url={https://arxiv.org/abs/2503.20215}, 
}

@misc{radford2022robustspeechrecognitionlargescale,
      title={Robust Speech Recognition via Large-Scale Weak Supervision}, 
      author={Alec Radford and Jong Wook Kim and Tao Xu and Greg Brockman and Christine McLeavey and Ilya Sutskever},
      year={2022},
      eprint={2212.04356},
      archivePrefix={arXiv},
      primaryClass={eess.AS},
      url={https://arxiv.org/abs/2212.04356}, 
}

@article{DBLP:journals/jstsp/ChenWCWLCLKYXWZ22,
  author       = {Sanyuan Chen and
                  Chengyi Wang and
                  Zhengyang Chen and
                  Yu Wu and
                  Shujie Liu and
                  Zhuo Chen and
                  Jinyu Li and
                  Naoyuki Kanda and
                  Takuya Yoshioka and
                  Xiong Xiao and
                  Jian Wu and
                  Long Zhou and
                  Shuo Ren and
                  Yanmin Qian and
                  Yao Qian and
                  Jian Wu and
                  Michael Zeng and
                  Xiangzhan Yu and
                  Furu Wei},
  title        = {WavLM: Large-Scale Self-Supervised Pre-Training for Full Stack Speech
                  Processing},
  journal      = {{IEEE} J. Sel. Top. Signal Process.},
  volume       = {16},
  number       = {6},
  pages        = {1505--1518},
  year         = {2022},
  url          = {https://doi.org/10.1109/JSTSP.2022.3188113},
  doi          = {10.1109/JSTSP.2022.3188113},
  bibsource    = {dblp computer science bibliography, https://dblp.org}
}

@misc{chen2024eres2netv2boostingshortdurationspeaker,
      title={ERes2NetV2: Boosting Short-Duration Speaker Verification Performance with Computational Efficiency}, 
      author={Yafeng Chen and Siqi Zheng and Hui Wang and Luyao Cheng and Qian Chen and Shiliang Zhang and Junjie Li},
      year={2024},
      eprint={2406.02167},
      archivePrefix={arXiv},
      primaryClass={eess.AS},
      url={https://arxiv.org/abs/2406.02167}, 
}

@inproceedings{DBLP:conf/icassp/ReddyGC21,
  author       = {Chandan K. A. Reddy and
                  Vishak Gopal and
                  Ross Cutler},
  title        = {Dnsmos: {A} Non-Intrusive Perceptual Objective Speech Quality Metric
                  to Evaluate Noise Suppressors},
  booktitle    = {{IEEE} International Conference on Acoustics, Speech and Signal Processing,
                  {ICASSP} 2021, Toronto, ON, Canada, June 6-11, 2021},
  pages        = {6493--6497},
  publisher    = {{IEEE}},
  year         = {2021},
  url          = {https://doi.org/10.1109/ICASSP39728.2021.9414878},
  doi          = {10.1109/ICASSP39728.2021.9414878},
  bibsource    = {dblp computer science bibliography, https://dblp.org}
}

@inproceedings{DBLP:conf/slt/BabaNSS24,
  author       = {Kaito Baba and
                  Wataru Nakata and
                  Yuki Saito and
                  Hiroshi Saruwatari},
  title        = {The {T05} System for the voicemos challenge 2024: Transfer Learning
                  from Deep Image Classifier to Naturalness {MOS} Prediction of High-Quality
                  Synthetic Speech},
  booktitle    = {{IEEE} Spoken Language Technology Workshop, {SLT} 2024, Macao, December
                  2-5, 2024},
  pages        = {818--824},
  publisher    = {{IEEE}},
  year         = {2024},
  url          = {https://doi.org/10.1109/SLT61566.2024.10832315},
  doi          = {10.1109/SLT61566.2024.10832315},
  bibsource    = {dblp computer science bibliography, https://dblp.org}
}

@inproceedings{feng-etal-2026-rectifying,
    title = "Rectifying the Emotional Flow: Aligning Priors and Dynamic Guidance for High-Arousal Text-to-Speech",
    author = "Feng, Fangming  and
      Fu, Dongjie  and
      Xie, Zequn  and
      Zhang, Yu  and
      Wu, Yangyang  and
      Zhao, Zhou  and
      Jin, Tao",
    editor = "Liakata, Maria  and
      Moreira, Viviane P.  and
      Zhang, Jiajun  and
      Jurgens, David",
    booktitle = "Proceedings of the 64th Annual Meeting of the {A}ssociation for {C}omputational {L}inguistics (Volume 1: Long Papers)",
    month = jul,
    year = "2026",
    address = "San Diego, California, United States",
    publisher = "Association for Computational Linguistics",
    url = "https://aclanthology.org/2026.acl-long.998/",
    doi = "10.18653/v1/2026.acl-long.998",
    pages = "21874--21888",
    ISBN = "979-8-89176-390-6"
}

@misc{lin2026emolipolistwisepreferenceoptimization,
      title={Emo-LiPO: Listwise Preference Optimization for Fine-Grained Emotion Intensity Control in LLM-based Text-to-Speech}, 
      author={Yihang Lin and Li Zhou and Congwei Cao and Dongchu Xie and Xiaoxue Gao and Chen Zhang and Haizhou Li},
      year={2026},
      eprint={2606.13006},
      archivePrefix={arXiv},
      primaryClass={cs.SD},
      url={https://arxiv.org/abs/2606.13006}, 
}

@misc{huang2024voicemoschallenge2024speech,
      title={The VoiceMOS Challenge 2024: Beyond Speech Quality Prediction}, 
      author={Wen-Chin Huang and Szu-Wei Fu and Erica Cooper and Ryandhimas E. Zezario and Tomoki Toda and Hsin-Min Wang and Junichi Yamagishi and Yu Tsao},
      year={2024},
      eprint={2409.07001},
      archivePrefix={arXiv},
      primaryClass={cs.SD},
      url={https://arxiv.org/abs/2409.07001}, 
}

@article{livingstone2018ravdess,
  title={The Ryerson Audio-Visual Database of Emotional Speech and Song (RAVDESS):
         A dynamic, multimodal set of facial and vocal expressions in North American English},
  author={Livingstone, Steven R. and Russo, Frank A.},
  journal={PLOS ONE},
  volume={13},
  number={5},
  pages={e0196391},
  year={2018},
  doi={10.1371/journal.pone.0196391}
}
\bibliographystyle{iclr2027_conference}

\clearpage
\appendix
\section{Alignment with Human Judgments under Class Imbalance}
\label{app:reward_alignment}

As described in Section~\ref{sec:3.1}, the held-out evaluation set contains $816$ positive and $184$ negative utterances, reflecting the natural distribution of TTS rollouts. The positive/negative counts for angry, happy, neutral, sad, and surprised are $196$/$4$, $128$/$72$, $198$/$2$, $168$/$32$, and $126$/$74$, respectively.

Under this distribution, a constant-positive predictor achieves $81.6\%$ agreement without discriminating between successful and unsuccessful expressions. Since agreement is sensitive to class prevalence, we additionally report balanced accuracy (BA), sensitivity, and specificity.

\begin{table}[htbp]
    \centering
    \caption{Agreement with human judgments and class-specific evaluation metrics (\%) for emotion reward models on synthesized speech.}
    \vspace{0.1in}
    \label{tab:rm_class_metrics}
    \begin{tabular}{lcccc}
        \toprule
        \textbf{Reward Model} & \textbf{Agreement} & \textbf{BA} & \textbf{Sensitivity} & \textbf{Specificity} \\
        \midrule
        Emotion2vec      & 58.7 & 68.2 & 53.2 & 83.2 \\
        Qwen2.5-Omni     & 36.4 & 57.5 & 24.1 & \textbf{90.8} \\
        Emotion2vec-SFT  & 63.9 & 71.4 & 59.6 & 83.2 \\
        Qwen2.5-Omni-SER & \textbf{84.1} & \textbf{72.6} & \textbf{90.8} & 54.3 \\
        \bottomrule
    \end{tabular}
\end{table}

As shown in Table~\ref{tab:rm_class_metrics}, Qwen2.5-Omni-SER improves sensitivity from $53.2\%$ to $90.8\%$ and BA from $68.2\%$ to $72.6\%$ compared with Emotion2vec. These improvements demonstrate better recognition of human-accepted emotional expressions, although the lower specificity indicates remaining difficulties in identifying unsuccessful expressions.

Notably, Emotion2vec-SFT and Qwen2.5-Omni-SER achieve comparable BA but exhibit substantially different sensitivity and specificity. During early-stage GRPO, low sensitivity may lead to identical negative emotion rewards for candidates with weak but recognizable emotional cues, whereas excessive positive predictions may also limit reward discrimination. Since GRPO relies on group-relative reward differences rather than global classification accuracy, comparable BA does not necessarily imply equivalent reward effectiveness. This highlights the importance of downstream policy evaluation, although further rollout-level analysis is needed to verify this mechanism.

\section{Ablation of multi-objective rewards}
\label{app:duration_ablation}
We conduct an ablation study to investigate the effects of the ASR reward and the duration-reward coefficient $\lambda_{\mathrm{dur}}$ during GRPO training. All ablation models are trained using the same 15K training data described in Section~\ref{sec:5.1} and otherwise identical training
settings. Except for the ablation without the ASR reward, all training configurations differ only in $\lambda_{\mathrm{dur}}$.

For evaluation, we report WER computed by Whisper-Large-V3, Average Duration Ratio (ADR), Prolonged Speech Rate (PSR), and mean opinion score (MOS) predicted by UTMOSv2. To assess duration consistency, we define ADR as the average ratio of synthesized speech duration to its corresponding real reference:
\begin{equation}
    \mathrm{ADR} = \frac{1}{N}\sum_{i=1}^{N}
    \frac{d_i^{\mathrm{gen}}}{d_i^{\mathrm{ref}}},
\end{equation}
where $d_i^{\mathrm{gen}}$ and $d_i^{\mathrm{ref}}$ denote the durations of the synthesized and reference speech, respectively. An ADR closer to 1 indicates better overall duration consistency. To further capture severe speech prolongation, we define PSR as the percentage of synthesized utterances whose duration exceeds $1.5$ times that of their corresponding reference speech.

\begin{table}[h]
\centering
\caption{Ablation study of the ASR reward and duration-reward coefficient $\lambda_{\mathrm{dur}}$. ADR denotes the average ratio between the duration of generated speech and that of the reference speech. PSR(\%) denotes the percentage of generated utterances whose duration exceeds $1.5$ times that of the reference speech. -- indicates metrics not reported because the generated speech is largely unintelligible.}
\label{App:table}
\vspace{0.1in}
\begin{tabular}{lcccc}
\toprule
\textbf{Setting}
& \textbf{WER$\downarrow$}
& \textbf{ADR$\rightarrow 1$}
& \textbf{PSR$\downarrow$}
& \textbf{MOS$\uparrow$} \\
\midrule
$R_{\mathrm{emo}}$
& $78.95$ & -- & -- & -- \\
$R_{\mathrm{emo}}+R_{\mathrm{asr}}$
& $3.62$ & $1.16$ & $7.7$ & $3.19$ \\
\quad $+R_{\mathrm{dur}}$ ($\lambda_{\mathrm{dur}}=0.5$)
& $3.50$ & $1.13$ & $3.5$ & $3.17$ \\
\quad $+R_{\mathrm{dur}}$ ($\lambda_{\mathrm{dur}}=1.0$)
& $3.39$ & $1.13$ & $0.0$ & $3.18$ \\
\bottomrule
\end{tabular}
\end{table}

Table~\ref{App:table} demonstrates that the ASR reward is essential for preserving content fidelity. Optimizing only $R_{\mathrm{emo}}$ increases WER to $78.95\%$, making the generated speech largely unintelligible. We therefore include $R_{\mathrm{asr}}$ in all remaining configurations. Increasing $\lambda_{\mathrm{dur}}$ effectively mitigates abnormal speech
prolongation without compromising content fidelity or perceptual quality. In particular, setting $\lambda_{\mathrm{dur}}=1.0$ reduces PSR from $7.7\%$ to $0.0\%$, while maintaining a low WER and an ADR of $1.13$. The predicted MOS also remains comparable to that without the duration reward ($3.18$ vs.\ $3.19$). Based on this trade-off, we set $\lambda_{\mathrm{dur}}=1.0$ in the final training configuration.

\section{Prompts for SER and TTS Inference}
\label{app:prompts}

\subsection{Emotion Reward Model Prompts}

We use the following prompt for emotion label prediction with both
Qwen2.5-Omni and Qwen2.5-Omni-SER during emotional TTS training.

\begin{center}
\begin{tcolorbox}[
    enhanced jigsaw,
    breakable,
    width=0.92\linewidth,
    colback=gray!12,
    colframe=gray!35,
    boxrule=0.4pt,
    arc=2pt,
    left=8pt,
    right=8pt,
    top=8pt,
    bottom=8pt
]
\small

\textbf{Input:}
\texttt{[AUDIO]}

\vspace{0.7em}
Given the audio input, classify the speaker's emotion.

\vspace{0.7em}
\textbf{Emotion categories (choose exactly one):} 

-- angry \quad -- happy \quad -- neutral \quad -- sad \quad -- surprised

\vspace{0.7em}
\textbf{Rule:}
Output only the emotion label in lowercase, without punctuation.

\vspace{0.7em}
\textbf{Output format:} 
\texttt{<emotion\_label>}
\end{tcolorbox}
\end{center}

\subsection{Commercial TTS Model Inference Prompts}

% For commercial TTS model evaluation, we use the following model-specific prompts to synthesize speech with the target emotion.

\paragraph{GPT-4o-TTS.}
GPT-4o-TTS accepts the emotional instruction and synthesis text
through separate \texttt{instructions} and \texttt{text} fields. We
use the following emotion-specific instructions.
\begin{center}
\begin{tcolorbox}[
    enhanced jigsaw,
    breakable,
    width=0.92\linewidth,
    colback=gray!12,
    colframe=gray!35,
    boxrule=0.4pt,
    arc=2pt,
    left=8pt,
    right=8pt,
    top=8pt,
    bottom=8pt
]
\small
\raggedright

\textbf{Angry:} Speak with a clearly angry, irritated tone, raised voice, and sharp,
tense delivery.

\vspace{0.5em}
\textbf{Happy:} Speak in a cheerful, bright, and energetic tone, clearly sounding
happy.

\vspace{0.5em}
\textbf{Neutral:} Speak in a neutral, calm, and balanced tone, with no strong emotion.

\vspace{0.5em}
\textbf{Sad:} Use a quiet, heavy voice, as if you are deeply disappointed and
emotionally tired.

\vspace{0.5em}
\textbf{Surprised:} Speak with clear surprise and sudden excitement, with noticeable
changes in pitch.
\end{tcolorbox}
\end{center}
\paragraph{Gemini-2.5-Pro.}
For Gemini-2.5-Pro, we combine the emotion and text in a single instruction.
\begin{center}
\begin{tcolorbox}[
    enhanced jigsaw,
    breakable,
    width=0.92\linewidth,
    colback=gray!12,
    colframe=gray!35,
    boxrule=0.4pt,
    arc=2pt,
    left=8pt,
    right=8pt,
    top=8pt,
    bottom=8pt
]
\small
\raggedright

Say the following sentence in a \texttt{[EMOTION]} tone:
\texttt{[TEXT]}
\end{tcolorbox}
\end{center}

\section{Human Evaluation Protocol and Annotation Guidelines}
\label{app:Evaluation Protocol}

\paragraph{Annotation task.}
Human evaluation is conducted for both reward model assessment and TTS evaluation. Annotators assign a binary label (Positive or Negative) based on the target emotion. Reward model evaluation adopts a moderately relaxed criterion that accepts weak but recognizable emotional cues, whereas human ESR evaluation requires clearly perceptible target emotions. Judgments primarily rely on prosodic and paralinguistic characteristics, including pitch, energy, speaking rate, stress, and voice quality, rather than textual sentiment alone.

\paragraph{Emotion-wise guidelines.}
Annotators are provided with the following reference cues for the five target emotions.
These cues are intended to support consistent judgments rather than serve as strict
requirements, since emotional realization may vary across speakers and linguistic
content.

\begin{center}
\begin{tcolorbox}[
    enhanced jigsaw,
    breakable,
    width=0.92\linewidth,
    colback=gray!12,
    colframe=gray!35,
    boxrule=0.4pt,
    arc=2pt,
    left=8pt,
    right=8pt,
    top=8pt,
    bottom=8pt
]
\small
\raggedright

\textbf{Angry:}\par
A forceful and intense delivery, typically characterized by increased
vocal energy, a tense voice quality, prominent stress, or a shout-like
manner.

\vspace{0.5em}
\textbf{Happy:}\par
A positive and animated delivery, often conveyed through a bright voice
quality, lively rhythm, rising pitch movements, or an audible smiling or
laughter-like quality.

\vspace{0.5em}
\textbf{Neutral:}\par
An even and controlled delivery with stable pitch, energy, and speaking
rate, without salient emotional emphasis or coloration.

\vspace{0.5em}
\textbf{Sad:}\par
A subdued delivery, commonly associated with reduced energy, a slower
speaking rate, lower or falling pitch, and a soft, heavy, or sigh-like
voice quality.

\vspace{0.5em}
\textbf{Surprised:}\par
A sudden and marked prosodic change, such as an abrupt rise in pitch or
energy, emphatic stress, or a brief exclamatory delivery that conveys an
unexpected reaction.

\end{tcolorbox}
\end{center}

\paragraph{Annotation and adjudication.}
For each model and evaluation condition, two annotators independently listen to each synthesized utterance once and assign a label. Annotators were blinded to system identity, and utterances were presented in randomized order. If their judgments
agree, the shared annotation is used as the final label. 
If the two initial judgments disagree, the utterance is independently evaluated by an additional annotator, and a fourth annotator is consulted when further adjudication is required. The Emotion Success Rate is then computed
from the adjudicated labels as 
\begin{equation}
    \mathrm{ESR}
    =
    \frac{1}{N}
    \sum_{i=1}^{N}
    \mathbb{I}\!\left[y_i=\mathrm{Positive}\right]
    \times 100\%,
\end{equation}
where $N$ is the number of evaluated utterances and $y_i$ is the final human judgment for the $i$-th utterance. This two-stage annotation procedure reduces individual subjectivity while ensuring that every disagreement receives an additional independent evaluation.

\section{Human Evaluation of Speech Naturalness}
\label{app:human_mos}

As discussed in Section~\ref{sec:5.2}, although \textsc{Dr.EMO} substantially enhances emotional expressiveness, its improvements are accompanied by a decrease in automatic MOS estimates. To investigate whether such reductions reflect a degradation in human-perceived speech naturalness, we conduct an additional human Mean Opinion Score (MOS) evaluation on the vanilla CosyVoice2 and CosyVoice3 backbones and their \textsc{Dr.EMO}-trained checkpoints. Specifically, we randomly sample $250$ utterances from the evaluation set of each system, evenly distributed across the five target emotions ($50$ utterances per emotion), yielding a total of $1,000$ utterances across four systems. Annotators evaluate the naturalness of each utterance independently of the success of its target emotion expression.

\begin{table}[h]
    \centering
    \caption{Human MOS results of the vanilla TTS backbones and their \textsc{Dr.EMO}-trained checkpoints.}
    \vspace{0.1in}
    \label{tab:human_mos}
    \begin{tabular}{lcc}
        \toprule
        \textbf{Model} & \textbf{Vanilla} & \textbf{\textsc{Dr.EMO}} \\
        \midrule
        CosyVoice2 & 3.792 & 3.812 \\
        CosyVoice3 & 3.820 & 3.840 \\
        \bottomrule
    \end{tabular}
\end{table}

As shown in Table~\ref{tab:human_mos}, both \textsc{Dr.EMO}-trained models achieve comparable human MOS scores to their backbones, with a slight increase of $0.020$ on both backbones. Despite the decreases in automatic MOS estimates, human evaluation reveals no corresponding reduction in mean perceived naturalness. These results provide complementary perceptual evidence that \textsc{Dr.EMO} substantially enhances emotional expressiveness while largely preserving speech naturalness.

\section{Case Study on Emotional Speech}
\label{app:case study}

\begin{figure}[h]
    \centering

    \begin{minipage}{0.49\linewidth}
        \centering
        \includegraphics[width=\linewidth]
        {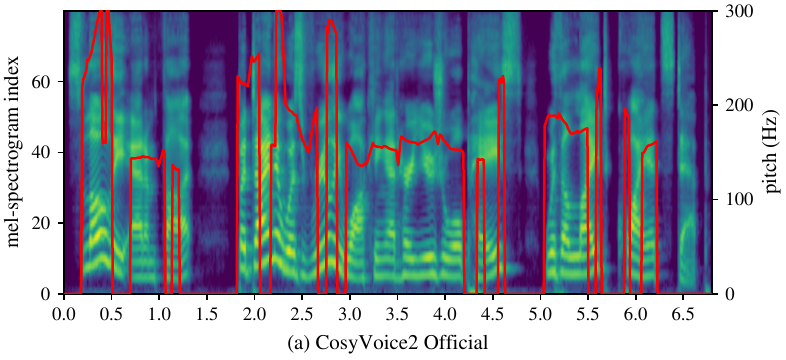}
    \end{minipage}
    \hfill
    \begin{minipage}{0.49\linewidth}
        \centering
        \includegraphics[width=\linewidth]
        {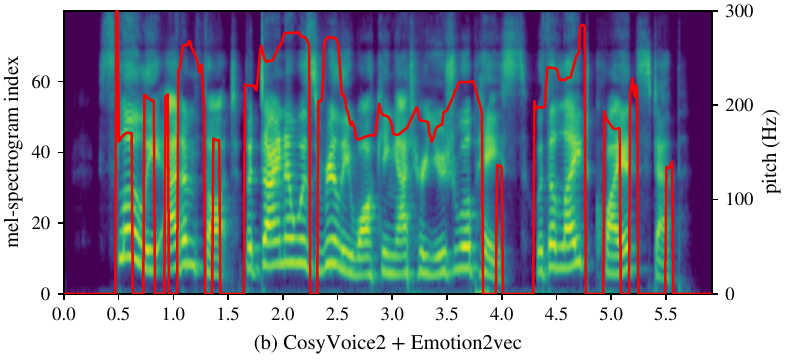}
    \end{minipage}

    \vspace{1mm}

    \begin{minipage}{0.49\linewidth}
        \centering
        \includegraphics[width=\linewidth]
        {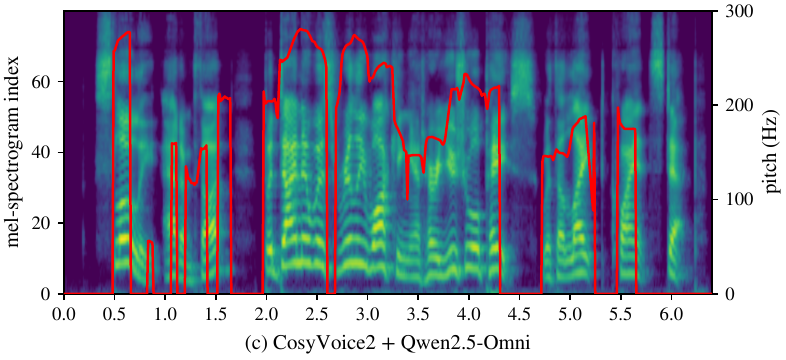}
    \end{minipage}
    \hfill
    \begin{minipage}{0.49\linewidth}
        \centering
        \includegraphics[width=\linewidth]
        {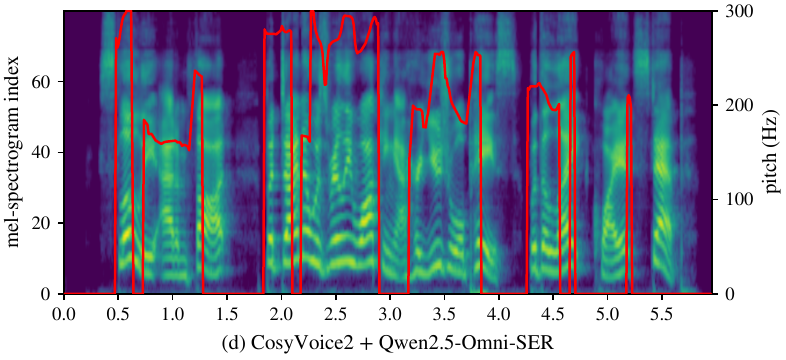}
    \end{minipage}

    \caption{
    Mel-spectrograms and $F_0$ contours for the same text
    synthesized under the \textit{Happy} condition by the CosyVoice2-based
    models: (a) Official, (b) Emotion2vec, (c) Qwen2.5-Omni, and
    (d) Qwen2.5-Omni-SER. The red curves represent $F_0$ according to
    the right vertical axis.
    }
    \label{fig:cv2_mel}
\end{figure}

\begin{figure}[h]
    \centering

    \begin{minipage}{0.49\linewidth}
        \centering
        \includegraphics[width=\linewidth]
        {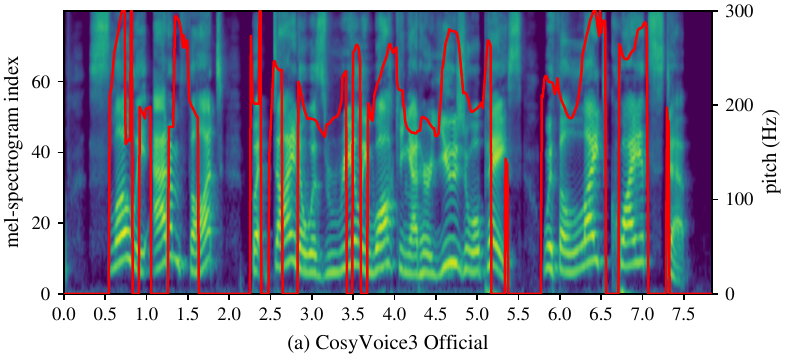}
    \end{minipage}
    \hfill
    \begin{minipage}{0.49\linewidth}
        \centering
        \includegraphics[width=\linewidth]
        {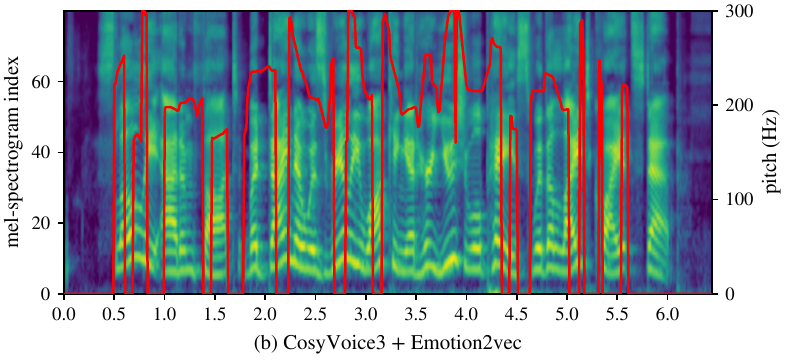}
    \end{minipage}

    \vspace{1mm}

    \begin{minipage}{0.49\linewidth}
        \centering
        \includegraphics[width=\linewidth]
        {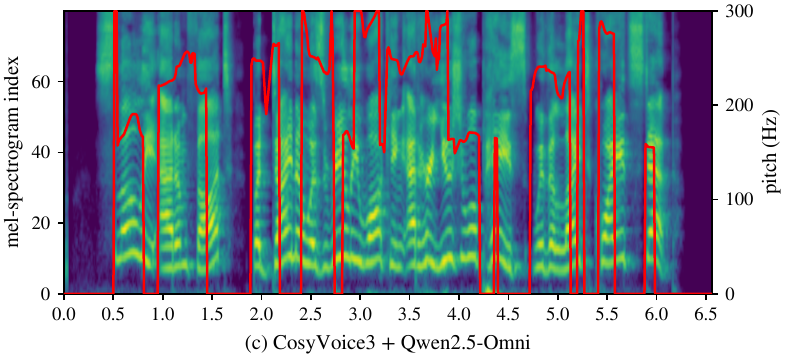}
    \end{minipage}
    \hfill
    \begin{minipage}{0.49\linewidth}
        \centering
        \includegraphics[width=\linewidth]
        {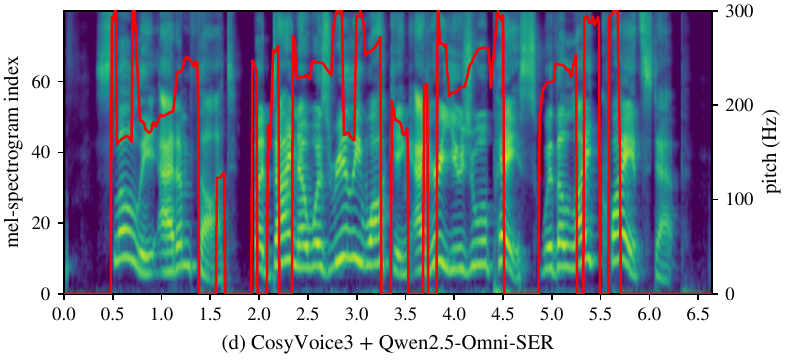}
    \end{minipage}

    \caption{
    Mel-spectrograms and $F_0$ contours for the same text
    synthesized under the \textit{Happy} condition by the CosyVoice3-based
    models: (a) Official, (b) Emotion2vec, (c) Qwen2.5-Omni, and
    (d) Qwen2.5-Omni-SER. The red curves represent $F_0$ according to
    the right vertical axis.
    }
    \label{fig:cv3_mel}
\end{figure}

We conduct a matched case study using the same text synthesized under the \textit{Happy} condition across eight model configurations. As shown in Figures~\ref{fig:cv2_mel} and~\ref{fig:cv3_mel}, each panel shows an 80-bin mel-spectrogram normalized over $[-80,0]$ dB, with the red curve denoting $F_0$. Relative to the corresponding Emotion2vec-reward variant, CosyVoice2 + Qwen2.5-Omni-SER increases median $F_0$ by $5.6\%$, $F_0$ range by $40.2\%$, and spectral flux by $3.8\%$. The mel-spectrogram shows greater variation in spectral energy, accompanied by a wider pitch range in the overlaid $F_0$ contour.

% ============================================================
% CosyVoice3: 2 x 2
% ============================================================

CosyVoice3 + Qwen2.5-Omni-SER also exhibits greater pitch variation, accompanied by richer high-frequency detail in the mel-spectrogram. Relative to its baseline, it increases median $F_0$ by $10.0\%$, $F_0$ range by $18.8\%$, and spectral flux by $3.4\%$. Whereas CosyVoice2 + Qwen2.5-Omni-SER  shows pronounced variation in energy and pitch, CosyVoice3 + Qwen2.5-Omni-SER combines pitch variation with finer spectral detail. Together, these observations suggest that the gains in emotional expressiveness are accompanied by complementary acoustic changes across the two backbones.

\end{document}